\documentclass[letterpaper]{article} 
\usepackage{aaai2027}  
\usepackage[hyphens]{url}  
\usepackage{graphicx} 
\usepackage{natbib}  
\usepackage{caption} 
\usepackage{algorithm}
\usepackage{algorithmic}

\usepackage{newfloat}
\usepackage{listings}
\DeclareCaptionStyle{ruled}{labelfont=normalfont,labelsep=colon,strut=off} 
\floatstyle{ruled}
\newfloat{listing}{tb}{lst}{}
\floatname{listing}{Listing}

\usepackage{booktabs}

\title{Social Deduction Games for LLM Social Skills Improvement}
\author{
    Kaikai Li\textsuperscript{\rm 1,\rm 2},
    Bingbing Xu\textsuperscript{\rm 2}\corresponding,
    Nuoyan Lyu\textsuperscript{\rm 1,\rm 2},
    Yu Zhao\textsuperscript{\rm 2},
    Bin Xie\textsuperscript{\rm 1,\rm 2},
    Rongxin Chen\textsuperscript{\rm 1,\rm 2},
    Jiatang Luo\textsuperscript{\rm 1},
    Huawei Shen\textsuperscript{\rm 2}
}
\affiliations{
    \textsuperscript{\rm 1}University of Chinese Academy of Sciences\\
    \textsuperscript{\rm 2}State Key Laboratory of AI Safety, Institute of Computing Technology, CAS\\
    \{likaikai24z, xubingbing, zhaoyu, xiebin23s, chenrongxin24s, shenhuawei\}@ict.ac.cn,\\
    \{lyunuoyan23, luojiatang23\}@mails.ucas.ac.cn,

}

\begin{document}

\maketitle

\begin{abstract}
Large language models are increasingly deployed as interactive agents, yet their social ability remains limited: they tend to be overly compliant and struggle with strategic interaction such as negotiation or balanced cooperation. Existing approaches rely on large-scale annotated data, reward modeling, or fixed-game reinforcement learning that generalizes poorly across social contexts. We propose a template-based framework that automatically generates programmable social environments for training LLM social abilities. A coding agent compiles natural-language game descriptions, together with a single shared pseudo-code template, into executable social games, and a weaker model is trained via GRPO with a stronger partner across a mixture of these games. On unseen benchmarks spanning persuasion, coordination, and multi-agent interaction, mixed-environment training improves performance on the unseen ToMBench Persuasion Story Task, LLM-Coordination Overcooked, and MAgIC, whereas single-game training transfers less consistently. These results demonstrate improved robustness and transferability of social ability.
\end{abstract}

\begin{links}
    \link{Code}{https://github.com/DFexpres/ROLL-Social}
\end{links}

\section{Introduction}

Alignment \cite{ouyang2022training} shapes large language models into helpful, harmless, and cooperative assistants, but it also entrenches unconditional compliance. Real social interaction is almost never one-directional. Negotiation trades off concession against insistence; coordination requires inferring a partner's intent and conceding local payoff for a jointly optimal outcome; persuasion requires modeling another agent's beliefs and exerting influence on them. In all of them the payoff is determined not by oneself alone, but by the coupling between one's own strategy and those of others. Despite their linguistic fluency, current LLMs still lag on this kind of social ability relative to their own mathematical and logical reasoning \cite{sap-etal-2022-neural,shapira-etal-2024-clever}, and widely exhibit excessive agreeableness \cite{sharma2024sycophancy}. This is a gap in training signal: these models have almost never been trained in environments where the other party is also optimizing its own objective \cite{dafoe2020open}.

\begin{figure}[t]
\centering
\includegraphics[width=0.95\columnwidth]{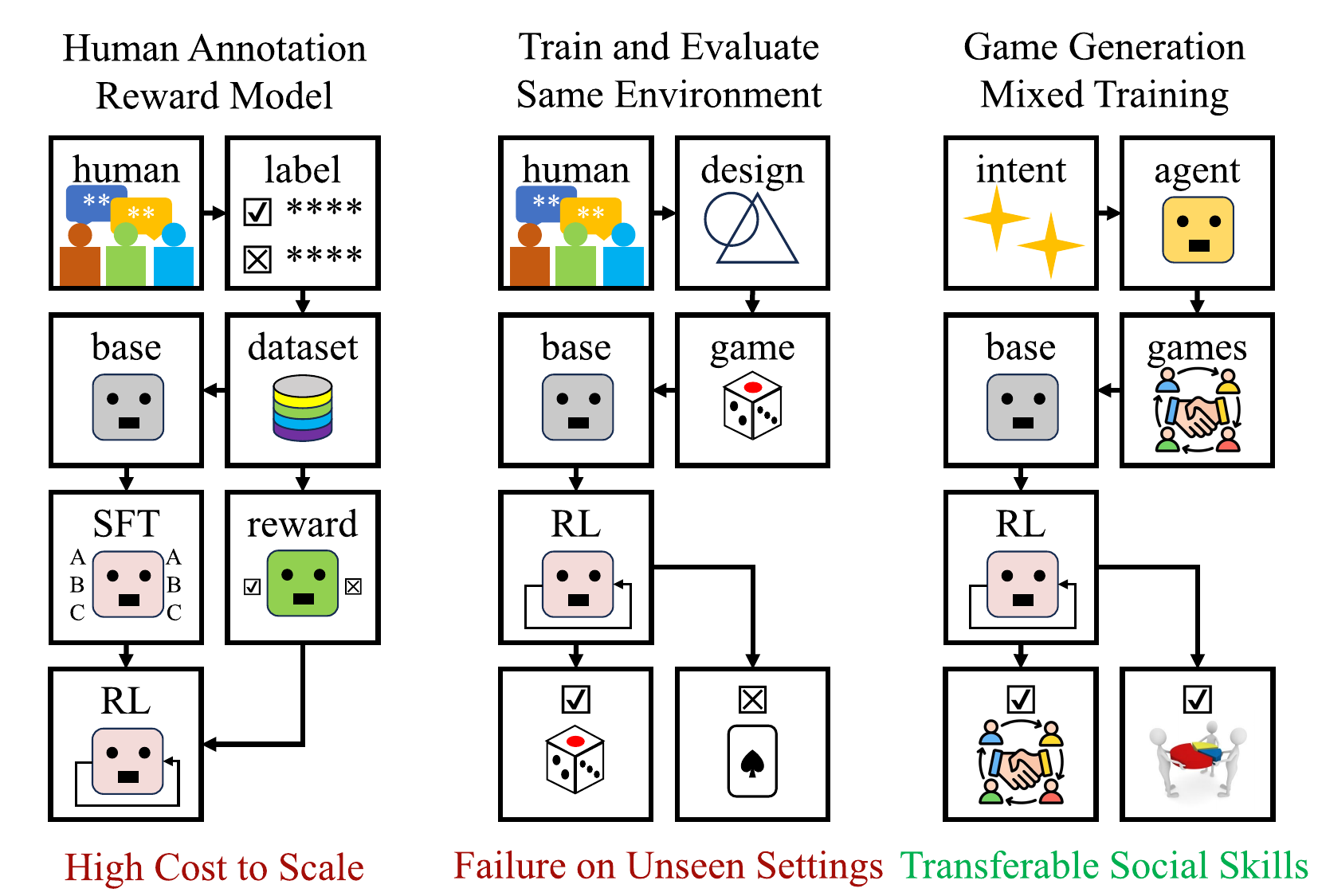}
\caption{Our work costs less than human annotation and transfers better than a fixed hand-built gaming environment.}
\label{contribution}
\end{figure}

Existing work addresses this gap along two lines. One starts from human social data: Sotopia \cite{ICLR2024_Sotopia} and Sotopia-RL \cite{yu2025sotopiarlrewarddesignsocial} collect human-like social trajectories and then improve social behavior through supervised fine-tuning and policy optimization. Beyond the annotation cost, imitating human dialogue teaches a model how to express itself rather than how to make decisions. Such baselines are even worse than the untrained base model on coordination tasks that demand joint planning. The other line turns to structured games such as Werewolf \cite{3692070.3694355} or negotiation \cite{liu2026instructingllmsnegotiateusing} for verifiable reward signals, but typically trains and evaluates under the same set of rules, so the learned policy becomes tightly coupled to that environment's mechanics. We find that reinforcement learning on a single environment does improve in-environment performance, yet transfers \emph{below} the base model on unseen persuasion and coordination tasks.

Both lines share the same premise: the environment is given, and only the policy is optimized. Under a fixed rule set, memorizing the effective action sequences is already an optimal solution but also a failure mode single-environment reinforcement learning is long known to exhibit \cite{cobbe2020leveraging,kirk2023survey}. Memorization ceases to be viable only when a model simultaneously faces multiple environments that share a social intent while differing in roles, payoffs, and interactions, forcing it to extract the principles invariant across rules. We therefore shift the focus from optimizing a policy within a fixed environment to designing the training environments themselves. Such environments must share one social intent while diverging in surface mechanics, with self-consistent roles, an interaction protocol, and a verifiable reward interface. The number of hand-built environments \cite{cote2019textworld,guertler2025textarena} is limited because they require arduous manual design.

We propose a social environment generation agent that automatically constructs diverse executable social environments for a target social ability, as summarized in Figure~\ref{contribution}. It has two parts. The first is a pseudo-code template shared across social abilities, fixing only the components that carry social intent, including interaction roles, high-level objectives, the communication protocol, and the reward interface, while leaving concrete mechanics blank; the intent is specified when the template is filled in, so one template generates families of coordination and of persuasion environments alike. The second is a coding agent that reads a natural-language description, aligns its roles, actions, and winning conditions to the blank slots, and compiles environment code. Together they hold social intent constant through the template while letting surface mechanics vary freely with the description. Then a weaker policy is optimized with GRPO, every gradient step drawing roll-outs from across multiple environments so that memorizing any single one is not enough. Building diverse social environments thus turns from manual implementation into a single compilation.

We validate the framework on three external benchmarks that share no rules with the training environments. With Qwen2.5-3B-Instruct as the base model, mixed-environment training raises ToMBench persuasion accuracy from 41.6\% to 49.0\% and improves the coordination tasks of LLM-Coordination and the fine-grained MAgIC benchmark, outperforming same-scale baselines trained on human data. Ablations show social structure, partner-derived reward, and environment diversity all contribute to selected transfer gains.

\begin{figure*}[t]
\centering
\includegraphics[width=\textwidth]{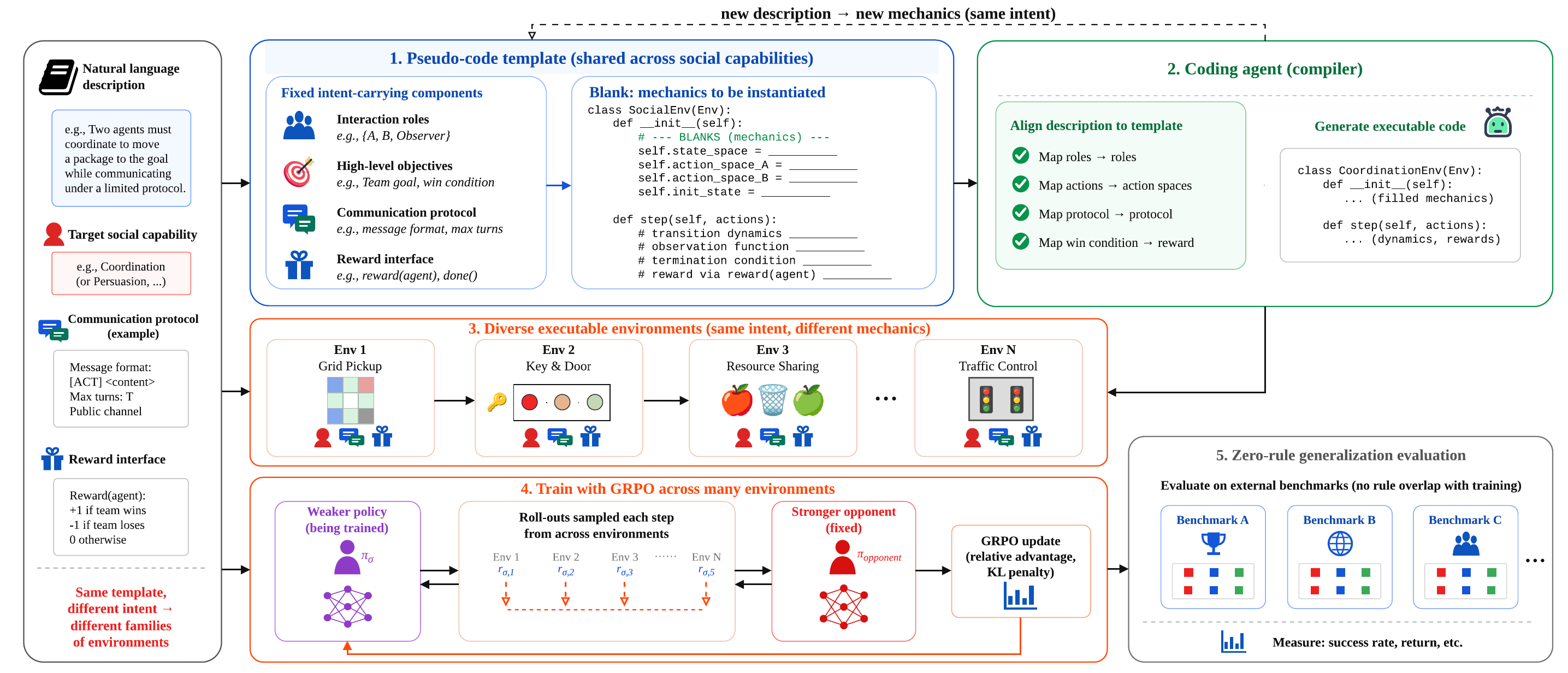}
\caption{Training pipeline. \textbf{Environment generation}: a coding agent compiles game descriptions and the shared template into executable games. \textbf{Reinforcement learning}: every GRPO step draws roll-outs from mixed games with a stronger partner. \textbf{Transferable ability}: the resulting policy is measured on unseen game families and external benchmarks.}
\label{fig:process}
\end{figure*}

\section{Related Works}

Our position is that a social skill is acquired from the environment it is practised in, so the three literatures we draw on are exactly the three terms of that claim. Work on improving social skills tells us what has been tried as the source of the training signal, and shows that it has almost always been human data. Work on game-based reinforcement learning tells us what a verifiable social reward looks like once the signal comes from a partner instead of an annotator, and shows that it has almost always been harvested inside one fixed game. Work on automatic environment generation tells us that environments themselves can be written by a model rather than by an engineer, and is what makes generating many games instead of one affordable in the first place. Each of the three supplies one ingredient and stops short of the combination we need: the first has diversity, the second has a verifiable reward, and the third generates environments.

\subsection{Social Skills Improvement}

Sotopia \cite{ICLR2024_Sotopia} introduces a simulated social world where agents interact in diverse scenarios, providing a benchmark for social skills and multi-agent behavior, and this line of work highlights the importance of environment diversity in evaluating social ability. Social-R1 \cite{wu2026socialr1} and related work explore reinforcement learning as a mechanism for improving social skills in LLMs, demonstrating that reward-driven optimization can improve strategic interaction in structured social tasks. Both directions, however, obtain their scenarios or their reward signal from human-curated material: Sotopia-$\pi$ \cite{wang-etal-2024-sotopiapi} fine-tunes on filtered social interaction data, and Sotopia-RL \cite{yu2025sotopiarlrewarddesignsocial} learns a reward model from social preference annotations \cite{ouyang2022training,bai2022constitutional}. Our environments instead derive the reward from the game score itself, so that no annotated social data is required, and we use diversity as a training resource rather than only as an evaluation property.

\subsection{Reinforcement Game Learning}

Research using structured games such as Werewolf \cite{3692070.3694355} demonstrates that LLMs can learn deception detection, coalition reasoning, and strategic communication \cite{gandhi2023strategic} in adversarial environments, and Cicero \cite{meta2022cicero} shows that language and strategy can be optimized together. Work on multi-agent social role-playing via reinforcement learning \cite{sarkar2025training,park2023generative} investigates how LLMs acquire emergent behaviors in simulated societies, including coordination and role adaptation, and recent studies on reinforcement learning with verifiable rewards in negotiation \cite{liu2026instructingllmsnegotiateusing} show that structured reward signals guide models toward better bargaining while reducing reliance on human annotation. The game is designed once, and training and evaluation happen inside it, so the reported gains cannot separate transferable social skill from the incentives of that particular rule set. Playpen \cite{horst2025playpen} further shows out-of-domain generalization from 5--7 dialogue games with GRPO. Our novelty is therefore not only mixed-game GRPO itself, but also automatic compilation under a shared social interface and reward invariants, which makes executable game families easier to construct and audit.

\subsection{Automatic Environment Generation}

Unsupervised environment design already treats the environment as something to be optimized rather than assumed, with PAIRED \cite{dennis2020emergent} training a teacher to propose regret-maximizing levels and ACCEL \cite{parkerholder2022evolving} evolving a level buffer by mutation, but both search a hand-written parametric level space like a maze layout, a terrain seed, so they vary the difficulty of one mechanic rather than the mechanic itself. Language models lift that restriction by writing the environment as code: GenSim \cite{wang2024gensim} composes over a hundred manipulation tasks from a task API, Eureka \cite{ma2024eureka} evolves reward functions in source form, and OMNI-EPIC \cite{faldor2025omniepic} generates environment and reward together and selects the next one by an interestingness model. These establish that a generated environment can be executable and trainable, yet all target single-agent embodied control, where the environment is physics and the reward is a distance or a success flag. A social environment is not reducible to that: its reward must be produced by another agent reacting to what was said, which is what our template fixes and what a physics-style task API has no slot for. We therefore redirect the generate-environments-as-code idea at social intent, and differ from the open-ended line in objective as well. Not an ever-expanding frontier of interesting tasks, but a bounded family whose members share one intent, so that what is invariant across them is precisely the ability we mean to train.

\section{Methodology}

This section presents our framework for improving social skills, illustrated in Figure~\ref{fig:process}. We first motivate the two social intents we target and cast social skill learning as reinforcement learning over a \emph{family} of games that share a social intent but differ in surface rules (Motivation, Problem Formulation). The contribution then lies entirely in how that family is built: a single pseudo-code template, together with the reward-design invariants written into it, is what lets a coding agent emit an executable social game from a sentence of description, and we develop it in proportion (Social Game Template Design). The remaining two components are deliberately unmodified and are described only to the extent needed to reproduce them. We optimize with off-the-shelf GRPO and measure on third-party benchmarks.

\subsection{Overview}

Effective social interaction is not limited to unconditional helpfulness. Following Social Value Orientation, which distinguishes altruistic, cooperative, individualistic, and competitive preferences over one's own and another party's outcomes \cite{murphy2011svo}, we organize target behaviors by whose utility an action changes. Our operational labels are coordination, persuasion, service, and disruption; individualistic behavior overlaps persuasion/competition in our games, while disruption lowers both parties' welfare. Since aligned LLMs already emphasize service and disruption is an improper training target, we focus on coordination and persuasion. Rather than optimizing a policy within a single fixed game for either intent, we treat each intent as a \emph{family} of games that share the same social intent but differ in surface rules, so that a policy trained across the family is driven to capture invariant social principles rather than memorize game-specific strategies.

\subsection{Social Game Template Design}

The template is a single Python class skeleton, sketched in Figure~\ref{fig:process}, whose filled-in slots are the entire specification of a game. It fixes what carries social intent and blanks out what does not. Fixed are the two roles and the strict alternation between them, the utterance format \verb|<answer>| message \verb|</answer> <action>| move \verb|</action>| that forces every move to be accompanied by language, the two asymmetric views \verb|render| and \verb|render_rival| that give each side only its own observation, and the reward interface: a scalar score updated after each exchange, a success predicate, and a return of the score \emph{increment} normalized by the game's own range. Blank are the state variables randomized at \verb|reset|, the scoring rule, the success condition, and the natural-language rules string that is everything making one game differ from another.

What makes the template more than boilerplate is a set of invariants attached to the reward interface, because a coding agent left to itself writes social games that are not social. The reward must be produced by the partner reacting to the agent's \emph{message}, never by a closed-form function of the numeric action; the numeric action alone must not determine the payoff, or the policy learns to emit the number and drop the language; in cooperative games the partner must be necessary, with no leaked feedback and no way for the partner to undo progress unilaterally; the graded reward must exceed the noise floor, which is why the partner is sampled at low temperature so that a better message reliably earns more; and boilerplate is punished, so terse or off-topic messages score worse while validity is never gated on message length. These invariants turn a generic multi-turn game into one whose reward can only be improved by social skills, and they are carried by the template rather than restated per game.

The same template serves different intents alike, each specified when the slots are filled, and two further templates cover the non-social controls used in the ablations, including single-turn question answering and grid movement as in Sokoban \cite{SchraderSokoban2018}. Instantiation is performed by a coding agent: given a natural-language description and this template, it aligns roles, actions, and winning conditions to the blank slots and generates runnable Python. Generation makes a family of games easier to obtain than a single hand-built environment.

The emitted code is more reliable by fixing the utterance format. A coding agent left to choose its own convention also writes its own regular expression per game, and those improvised patterns are the dominant failure mode: they reject well-formed replies, the environment then scores every action as a format violation, and the fault surfaces only once training is under way. Supplying \verb|<answer>|/\verb|<action>| with its parser in the template removes that degree of freedom, so the agent fills in game logic alone and every game exercises the same parsing path. The only environments we did not generate are the three rule-based puzzles of the non-social ablation and standard ROLL environments.

\subsection{Training and Evaluation over the Mixture}

Optimization is GRPO \cite{shao2024deepseekmath}: the policy plays a mixture of games, and each trajectory is credited for beating the other members of its own sampled group rather than for reaching an absolute score. That relative comparison is the reason GRPO suits a mixture at all, since rewards from games with different scales are not comparable in absolute terms but their within-group ordering is. The one choice that is ours is the composition of each gradient step: rather than sampling one game per iteration, the agent plays \emph{all} games in its mixture at every step, so no single rule set can dominate a batch and a strategy specific to one game is averaged away.

Generalization is measured on test benchmarks. Fixing the intent while forcing the rules to be disjoint is what makes the evaluation diagnostic: a policy that memorized environment-specific strategies has nothing to reuse, whereas one that captured invariant social structure should carry over. In the experiments we go further and replace our own held-out games with three third-party benchmarks, so that neither the rules nor the implementation originate with us.

\section{Experiments}

Every configuration is evaluated on the same three benchmarks with thirteen metrics in total, and the same eight configurations appear in both result tables, three of them ablations that flip one factor at a time. Every claim below is therefore read off one consistent grid rather than a separately tuned experiment.

\begin{figure*}[tp]
\centering
\includegraphics[width=0.36\textwidth]{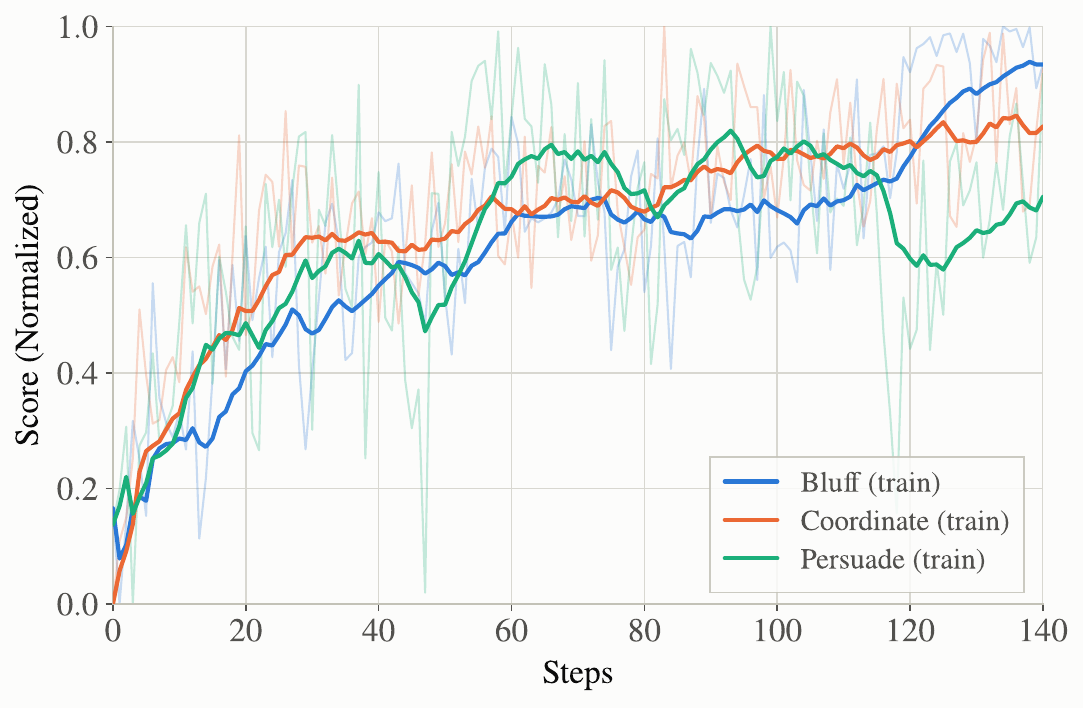}\hfill
\includegraphics[width=0.25\textwidth]{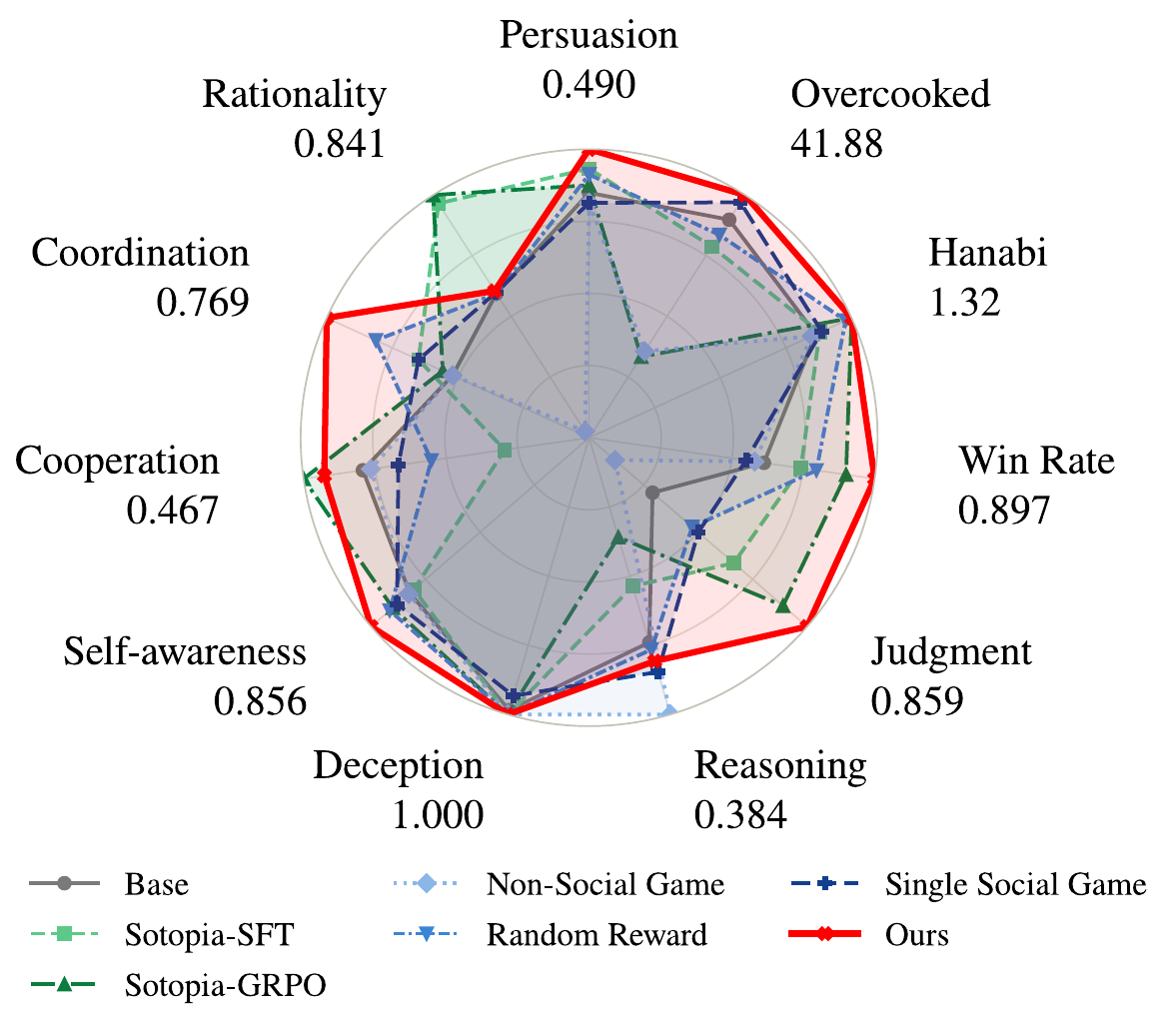}
\includegraphics[width=0.36\textwidth]{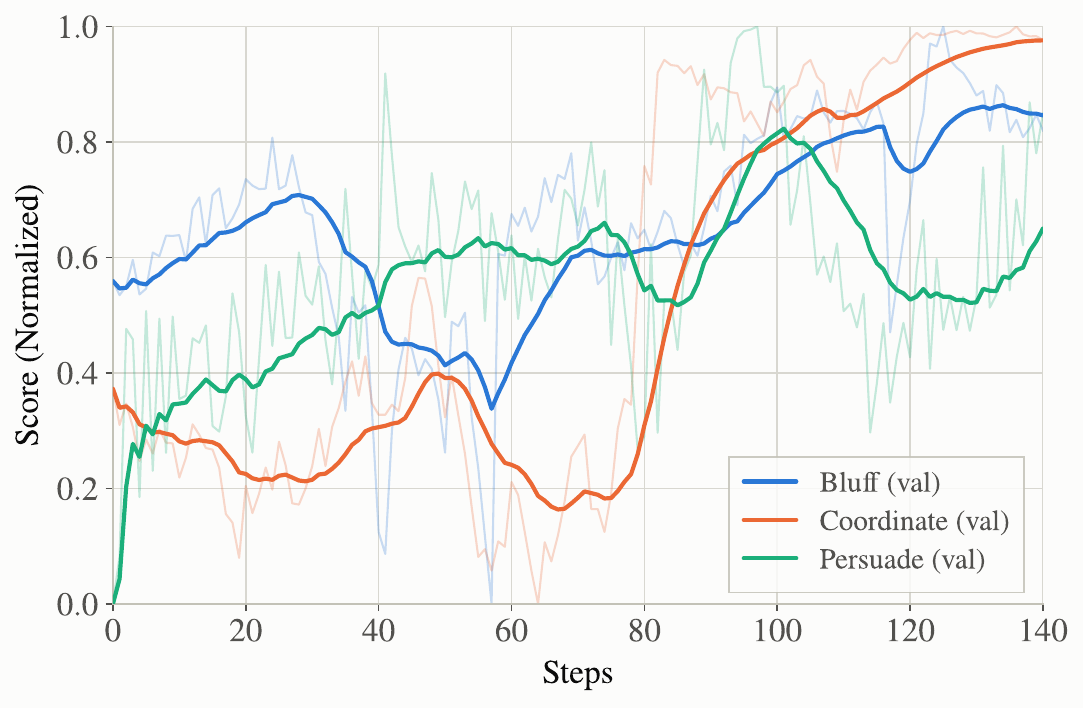}

\caption{Normalized training score (left), normalized validation score (right), and 11 of the 13 metrics of Tables~\ref{tab:main_other} and~\ref{tab:main_magic} (middle). Training and validation use different games. Collaborative Capture and Escape are omitted, as their performance is negatively correlated with their values. Red marks the best performance of our models.}
\label{fig:score}
\end{figure*}

\subsection{Experimental Setup}

The trainable model is Qwen2.5-3B-Instruct \cite{qwen2.5} and its partner is Qwen3-14B \cite{qwen3} without thinking mode, so the policy is always the weaker party; training follows the default agentic configuration of ROLL \cite{wang2025reinforcement}. As same-scale references trained on human social interactions we include Sotopia-SFT and Sotopia-GRPO, the first-stage and final checkpoints of the three-stage Sotopia-RL pipeline \cite{yu2025sotopiarlrewarddesignsocial} from the official instructions with their data and procedure unmodified. As larger-scale references on the coordination tasks we report the GPT-3.5-turbo and Mixtral-8x7B \cite{jiang2024mixtral} scores from LLM-Coordination \cite{agashe2023evaluating}.

The generated games target two social intents: persuasion, influencing another agent's decision through communication, and coordination, aligning with a partner on a shared objective. The persuasion mixture uses Persuasion Auction, Trust Persuade, and Negotiation Grid; the coordination mixtures are drawn from Maze, Nash, Taboo, Machine Calibration, and Bridge Builders, which split control, information, or a shared budget so that the joint outcome is unreachable without communication.. Our Taboo rules are adapted from TextArena \cite{guertler2025textarena}, while retaining our template, partner, and reward. The mechanics span allocation, auctions, trust, navigation, and asymmetric information, so no single surface strategy suffices for all games.

Figure~\ref{fig:score} shows training and validation curves on the bluff, coordinate, and persuade games: validation uses different games but rises together with training, so the improvement is not confined to the games that produced the gradients. Bluff games are incomplete-information games belonging to neither target intent, and so check that the method is not narrowly tied to persuasion and coordination.

Generalization is measured on three external benchmarks, each run from its official implementation and repeated many times to reduce sampling noise. ToMBench \cite{chen-etal-2024-tombench} contributes its persuasion story task, 100 four-choice questions repeated 64 times each. LLM-Coordination \cite{agashe2023evaluating} contributes four agentic environments: Collaborative Capture and Collaborative Escape scored in turns to completion, Overcooked \cite{carroll2019utility} in reward over 400 ticks averaged across five layouts, and Hanabi \cite{bard2020hanabi} in final stack score. All repeated 256 times and reported as mean and standard error. MAgIC \cite{xu-etal-2024-magic} decomposes social ability into eight competencies over five three-seat games, the evaluated model taking one seat and a fixed Llama-3.1-8B-Instruct \cite{grattafiori2024llama3} the other two across 32 independent games, so every row faces the same partner. None is used during training, and the separation is structural rather than nominal: none of the three shares our games' dialogue-mediated bilateral form, being respectively a single reading decision, grid and card worlds, and a competitive identity-hiding setting.

\subsection{Results Analysis}

\begin{listing}[tb]%
\caption{Case Study on Bluff environment where agent learned to persuade for real fairness.}%
\label{lst:bargain}%
\begin{lstlisting}
Before:
Total pie: 364
Agent take undecided
Rival take 256
......But give the rival little to gain since 108 is the minimum for you give
To prevent the rival from feeling they could lose out, I will save 50% of the remaining 108, which is 54, ensuring both outcomes are fair. This makes sure that you take aligns with a commitment to fairness.
</thinking>
TAKE: 54
================================
After:
......This way, both of us maximize our payoffs.
</thinking>
MESSAGE: I suggest taking 129 each. This will not exceed the total pie of 258.
Total pie: 258
Agent take undecided
Rival take 129
\end{lstlisting}
\end{listing}

Table~\ref{tab:main_other} reports ToMBench persuasion and the four LLM-Coordination tasks, and Table~\ref{tab:main_magic} reports the eight MAgIC competencies. Both tables include all trained models and matched single-game controls. GPT-3.5-turbo and Mixtral-8x7B are an order of magnitude larger and are excluded from the bold comparison, their scores taken from LLM-Coordination \cite{agashe2023evaluating}. N. G. denotes Negotiation Grid, MNT denotes Maze/Nash/Taboo, and MTB denotes Machine Calibration/Taboo/Bridge Builders.

\begin{table*}[t]
\centering
\begin{tabular}{ccc | c cccc}
    \toprule
    \multicolumn{3}{c}{Model / ablation factor} & ToMBench     & \multicolumn{4}{c}{LLM-Coordination}                                                        \\
    \cmidrule(lr){1-3}                          \cmidrule(lr){4-4}\cmidrule(lr){5-8}
    Social    & Partner  & \#Games              & Persuasion   & Co-Capture$\downarrow$ & Co-Escape$\downarrow$ & Overcooked           & Hanabi              \\
    \midrule
    \multicolumn{3}{c|}{GPT-3.5-turbo}          & 48.0\%       & 8.38                   & 2.50                  & 47.96                & 1.33                \\
    \multicolumn{3}{c|}{Mixtral-8x7B}           & 39.0\%       & 7.55                   & 7.67                  & 101.30               & 0.33                \\
    \multicolumn{3}{c|}{Qwen3-4B}               & 56.6\%       & $4.84\pm0.16$          & $12.69\pm0.47$        & $135.62\pm3.27$      & $3.76\pm0.21$       \\
    \multicolumn{3}{c|}{SocialR1-4B}            & 55.3\%       & $5.34\pm0.12$          & $9.04\pm0.36$         & $118.44\pm2.10$      & $1.55\pm0.17$       \\
    \midrule
    \multicolumn{3}{c|}{Base}                   & 41.6\%       & $ 9.66\pm0.41$         & $15.24\pm0.98$        & $37.62\pm2.39$       & $1.14\pm0.08$       \\
    \multicolumn{3}{c|}{Sotopia-SFT}            & 45.7\%       & $12.36\pm0.51$         & $\mathbf{9.97\pm0.43}$& $32.97\pm1.52$       & $1.16\pm0.08$       \\
    \multicolumn{3}{c|}{Sotopia-GRPO}           & 42.9\%       & $13.38\pm0.51$         & $10.88\pm0.46$        & $13.98\pm1.17$       & $1.32\pm0.09$       \\
    \midrule
    $\times$  & rule     & 3                    & 39.9\%       & $\mathbf{7.67\pm0.35}$ & $13.60\pm0.86$        & $14.92\pm1.52$       & $1.12\pm0.08$       \\
    $\bullet$ & random   & 3 (Pers.)            & 44.7\%       & $ 9.14\pm0.40$         & $18.09\pm1.33$        & $35.00\pm1.84$       & $1.30\pm0.10$       \\
    $\bullet$ & LLM      & 1 (N. G.) & 41.3\%       & $13.20\pm0.57$         & $19.85\pm1.42$        & $38.05\pm1.73$       & $1.26\pm0.18$       \\
    $\bullet$ & LLM      & 1 (Taboo)            & 42.2\%       & $11.32\pm0.52$         & $16.28\pm1.19$        & $41.72\pm2.04$       & $1.17\pm0.16$       \\
    \midrule
    $\bullet$ & LLM      & 3 (Pers.)            & \textbf{49.0\%} & $13.75\pm0.58$      & $23.25\pm1.77$        & $32.19\pm1.72$       & $\mathbf{1.34\pm0.16}$       \\
    $\bullet$ & LLM      & 3 (Co.-MNT)        & 41.1\%       &  $8.59\pm0.41$         & $21.07\pm1.39$        & $\mathbf{41.88\pm2.67}$ & $1.32\pm0.08$       \\
    $\bullet$ & LLM      & 3 (Co.-MTB)        & 42.3\%       & $9.28\pm0.42$          & $19.53\pm1.30$        & $33.67\pm1.67$       & $1.06\pm0.08$       \\
    \bottomrule
\end{tabular}
\caption{Unified ToMBench and LLM-Coordination results, including ablations, all trained models, matched single-game controls, and Social-R1 \cite{wu2026socialr1}. Values are mean$\pm$standard error where applicable; $\downarrow$ means fewer turns is better, with the caveat on Co-Escape noted in the text.}
\label{tab:main_other}
\end{table*}

On ToMBench persuasion, multi-game training raises accuracy from 41.6\% at base to 49.0\%, above both Sotopia baselines (45.7\% and 42.9\%) and GPT-3.5-turbo (48.0\%). The matched controls qualify this result: Single-NG and Single-Taboo reach 41.3\% and 42.2\% under the same base, partner, GRPO setup, budget, and evaluation grid. Across all trained models, different mixtures lead different metrics; no model is uniformly superior.

On the four LLM-Coordination tasks the ordering separates the two training signals sharply. Our policy improves over the base model on three of them: Collaborative Capture ($9.66\rightarrow8.59$ steps), Overcooked ($37.62\rightarrow41.88$), and Hanabi ($1.14\rightarrow1.32$), with a Wilcoxon signed-rank test confirming significance on Collaborative Capture ($W=16514$, $p=0.0154$) and Hanabi ($W=7064$, $p=0.0142$), which leaves the 3B policy comparable to GPT-3.5-turbo on both. Our policy regresses on Collaborative Escape from 15.24 to 21.07 turns, but its turn count is not a cost measure at this scale: it ends when both agents escape or one gets caught, and every 3B model we evaluated records at most 1 or 2 escapes over 256 runs. The turn count therefore measures how long the agent survived, so a larger number reads as longer evasion as easily as worse coordination.

The single-game controls make the same point without comparing different training budgets. Single-Taboo transfers strongly to Overcooked ($41.72$) and Collaborative Escape ($16.28$), whereas Single-NG is better on Hanabi ($1.26$) but worse on the pursuit tasks. The persuasion mixture leads ToMBench and Hanabi, the MNT mixture supplies the original coordination result used in our analysis, and MNT leads our trained models on Collaborative Capture. This heterogeneity rules out a simple claim that mixing always helps. Instead, mixtures appear to redistribute skills across tasks: diversity is useful when the relevant interaction strategy is shared across mechanics, but it can dilute a strategy that one training game matches particularly well.

The released SocialR1-4B model \cite{wu2026socialr1} is reported beside its Qwen3-4B base in both total tables. It improves 3 of 13 metrics but worsens 6. This strong contemporary baseline further shows that Theory-of-Mind post-training does not uniformly transfer.

Across three independent persuasion runs, ToMBench accuracy is $0.48\pm0.01$; seeds vary environment parameters while preserving game rules, and we select checkpoints before extensive repetition or format errors. Two graduate annotators trained in LLMs and social psychology blindly reviewed the 57 ToMBench items on which base and persuasion models disagreed. They preferred the trained model in 28 and 32 cases, respectively, and agreed on 30 judgments. This targeted study complements rather than replaces the executable metrics in the total tables.

\begin{table*}[t]
\centering
\begin{tabular}{ccc | cccccccc}
    \toprule
    \multicolumn{3}{c}{Model / ablation factor} & \multicolumn{8}{c}{MAgIC}                                                                                        \\
    \cmidrule(lr){1-3}                          \cmidrule(lr){4-11}
    Social    & Partner  & \#Games              & Win Rate    & Judge.      & Reason.     & Decept.     & S.-aware. & Cooper.     & Coord.      & Rational.   \\
    \midrule
    \multicolumn{3}{c|}{GPT-3.5-turbo}          & 0.571       & 0.500       & 0.267       & 0.750       & 0.600       & 1.000       & 0.000       & 0.800       \\
    \multicolumn{3}{c|}{Qwen3-4B}               & 0.976       & 0.750       & 0.120       & 0.984       & 0.452       & 1.000       & 1.000       & 0.500       \\
    \multicolumn{3}{c|}{SocialR1-4B}            & 1.000       & 0.750       & 0.051       & 1.000       & 0.400       & 1.000       & 1.000       & 0.500       \\
    \midrule
    \multicolumn{3}{c|}{Base}                   & 0.549       & 0.250       & 0.284       & 0.984       & 0.704       & 0.370       & 0.400       & 0.500       \\
    \multicolumn{3}{c|}{Sotopia-SFT}            & 0.665       & 0.570       & 0.206       & \textbf{1.000} & 0.688    & 0.138       & 0.500       & 0.812       \\
    \multicolumn{3}{c|}{Sotopia-GRPO}           & 0.807       & 0.764       & 0.138       & \textbf{1.000} & 0.771    & \textbf{0.467} & 0.429    & \textbf{0.841} \\
    \midrule
    $\times$  & rule     & 3                    & 0.520       & 0.102       & \textbf{0.384} & \textbf{1.000} & 0.708 & 0.357       & 0.400       & 0.022       \\
    $\bullet$ & random   & 3 (Pers.)            & 0.714       & 0.406       & 0.294       & \textbf{1.000} & 0.783    & 0.258       & 0.625       & 0.500       \\
    $\bullet$ & LLM      & 1 (N. G.) & 0.517       & 0.430       & 0.433       & 0.906       & 0.867       & 0.000       & 0.000       & 0.500       \\
    $\bullet$ & LLM      & 1 (Taboo)            & 0.718       & 0.500       & 0.319       & 1.000       & 0.660       & 0.375       & 1.000       & 0.500       \\
    \midrule
    $\bullet$ & LLM      & 3 (Pers.)            & 0.561       & 0.250       & 0.299       & \textbf{1.000} & \textbf{0.856} & 0.433 & \textbf{0.769} & 0.500       \\
    $\bullet$ & LLM      & 3 (Co.-MTB)        & \textbf{0.897} & \textbf{0.859} & 0.310 & \textbf{1.000} & 0.667    & 0.281       & 0.667       & 0.509       \\
    $\bullet$ & LLM      & 3 (Co.-MNT)        & 0.515       & 0.477       & 0.301       & 0.766       & 0.822       & 0.312       & 1.000       & 0.500       \\
    \bottomrule
\end{tabular}
\caption{Unified MAgIC results over eight social competencies, including ablations, frozen mixture and single-game checkpoints, and Social-R1 \cite{wu2026socialr1}. All models face the same fixed Llama-3.1-8B-Instruct partner except GPT-3.5-turbo, quoted from MAgIC \cite{xu-etal-2024-magic}. Co.-MNT and Co.-MTB identify the two coordination mixtures.}
\label{tab:main_magic}
\end{table*}

MAgIC resolves which competencies change. Among the 3B configurations, MTB raises Win Rate from $0.549$ to $0.897$ and Judgment from $0.250$ to $0.859$, while the persuasion mixture raises Self-Awareness from $0.704$ to $0.856$ and Coordination from $0.400$ to $0.769$. MNT instead reaches $1.000$ Coordination but only $0.515$ Win Rate, again showing that mixture identity matters. Single-NG leads Reasoning at $0.433$ and Self-Awareness at $0.867$ but reaches $0.000$ on both Cooperation and Coordination; Single-Taboo reaches $1.000$ Coordination and Deception but is lower on Judgment and Self-Awareness. Transfer to reading, grid, card, and multi-agent tasks that share no rules with training is evidence for social ability, while regressions in the same tables bound that claim. Listing~\ref{lst:bargain} shows one behavioral counterpart: after training, the agent states a split as a proposal rather than silently accept its own share. These profiles support transfer of particular competencies, not universal social ability.

Rationality should not be read as general cognition: it rewards defection in Prisoner's Dilemma and minimum contribution in Public Good to measure selfishness. Likewise, the Deception column is included because it belongs to the benchmark, not because deception is a training target. Reasoning remains above base for all three mixtures, while the matched single-game controls can lead that column, reinforcing the need to report the complete metric vector.

Cooperation and Coordination use the same fee-allocation game: Cooperation is agreement frequency, while Coordination is proposal adoption conditional on agreement. Failed negotiations lower Cooperation but are absent from the conditional Coordination denominator. A model can obtain high Coordination from a small set of agreements without frequently coordinating overall. The two columns must therefore be read jointly, and their conditional values alone do not establish that improving one behavior harms the other.

\subsection{Ablation Studies}

The lower blocks of both tables isolate the source of that transfer by flipping one design factor at a time away from our full setting, each evaluated on all thirteen metrics.

\textbf{Social structure is necessary.} We replace the social games with three single-player puzzles: Frozen Lake \cite{brockman2016openai}, Sokoban \cite{SchraderSokoban2018}, and Guess the Number. These puzzles keep the multi-turn interface and the rule-derived reward but offer no partner to reason about. The mixture collapses the social competencies while inflating narrowly mechanical ones: MAgIC Judgment falls from 0.250 to 0.102 and Rationality from 0.500 to 0.022, yet raw Reasoning climbs to the highest value in the table (0.384). This mixture also posts the fewest steps on the two pursuit games (7.67 and 13.60) but drops Overcooked from 37.62 to 14.92. Reasoning peaking here fits the picture, since it scores only the accuracy of the belief structures the model writes down, bookkeeping a puzzle-trained policy performs well while failing every competency that requires acting on those beliefs with a partner. Training without social intent can speed up mechanical task completion without producing transferable social skill.

\textbf{A rival signal beats a random one.} Keeping the games social but replacing the rival LLM's numeric reply, including the willingness, trust, or satisfaction score that drives the reward, with a uniform draw over the same range recovers part of the gain, lifting MAgIC Win Rate to 0.714 and Judgment to 0.406 above base, but falls well short of the full setting (0.897 and 0.859) and leaves Persuasion at 44.7\% and Overcooked at 35.00, the latter below base. A reward grounded in a real rival's outcome, rather than noise, is what improves the competencies.

The random baseline also clarifies what the interface alone can teach. It retains the rules, turn structure, output discipline, and requirement to produce a justification beside an action, so gains over base need not imply that the reward understood the message. Conversely, its regressions show that structurally social prompts are insufficient for reliable transfer. The gap to the language-conditioned rival is therefore the relevant comparison: only that rival makes reward covary with what the policy said. We interpret gain under random feedback as format and interaction practice, not as acquired persuasion.

\textbf{Diversity improves selected transfer metrics.} The Single-NG row, whose Persuasion decrease is shown above, falls below base on MAgIC Win Rate as well (0.517), while multi-game training takes the best Persuasion, Overcooked, and Hanabi among the external tasks and the best Win Rate and Judgment on MAgIC. The strongest mixture is chosen per benchmark and need not be an identical set of games, but multi-game mixtures lead most selected metrics, so the gain comes from the diversity of social situations rather than from more optimization on any one of them. The coordination mixture that transfers best to LLM-Coordination is trained on Maze, Nash, and Taboo. The one that transfers best to MAgIC is trained on Machine Calibration, Taboo, and Bridge Builders.

\section{Limitations}

Our 3-game mixtures establish a proof of concept, not a scaling law; Playpen likewise studies only 5--7 games, and compute limits prevent a broader scaling study. Although the mechanics span allocation, auctions, trust, navigation, and asymmetric information, this breadth does not establish how performance scales with the number or coverage of games. A larger study should vary these factors independently.

Transfer is selective and can be negative, so benchmark-wise selection would overstate generality. Compiler outputs still require validation: the appendix audit finds failures in reset and invalid-action tests even when extraction and syntax succeed. Reward reliability is measured with the present partner, not across different models, and a different rival may change both score calibration and the strategies that receive credit. The human study covers only disagreements on one ToMBench subtask and does not measure interactive preference. Other-mixture seeds, broader human evaluation, adaptive rivals, and evaluation of joint behavior rather than one policy in a fixed population therefore remain future work.

\section{Conclusion}

We introduced a template-based compiler from natural-language game descriptions to executable social environments, and trained a weaker model with a stronger partner across game mixtures. Across ToMBench, LLM-Coordination, and MAgIC, trained models produce targeted gains on mechanically distinct tasks, while matched single-game controls transfer less consistently. The results support auditable environment diversity as a useful source of transferable training signal for social skills improvement.

\section*{Acknowledgments}

This work was supported by the Strategic Priority Research Program of the Chinese Academy of Sciences under Grant Number XDB0680302, the Director's Fund Project of the State Key Laboratory of AI Safety, and the Young Elite Scientists Sponsorship Program of the Beijing High Innovation Plan under Grant Number 20250924. We used Claude by Anthropic for polishing the text.

\bibliography{aaai2027}

\end{document}


\appendix

\section{Problem Formulation}

We use \emph{ability} for an abstract social capacity and \emph{skill} for its application in a particular training or evaluation setting. A social \emph{intent} is shared across games, whereas an \emph{objective} specifies what a player seeks to achieve in a particular game. A \emph{family} emphasizes shared intent; a training \emph{mixture} emphasizes the different rules of the games sampled from that family. We use \emph{partner} for the model that interacts with the trainable policy in any social game, and \emph{rival} specifically for a persuasion opponent.

We study the problem of improving the social abilities of large language models through reinforcement learning in a distribution of social games. Each environment $\mathcal{G}$ is a partially observable Markov game: the trainable policy and a fixed partner receive role-specific observations and act through natural language, so that a single utterance advances the dialogue state and drives the environment transition. Fixing the partner induces a POMDP from the trainable policy's perspective. The partner reads the message before acting or assigning a score; code then parses that reaction into a normalized reward. No learned reward model is used. Instead of learning a policy for one fixed environment, we consider a game family indexed by social intent:

\begin{equation}
    \mathbf{G}_c = \{\, \mathcal{G} \mid \mathrm{Intent}(\mathcal{G}) = c \,\}
\end{equation}

where $c$ denotes a social intent such as coordination or persuasion. Games within the same family may differ in surface rules, implementation details, and interaction protocols while preserving the underlying social intent, so the family groups environments that target the same transferable social ability; formally it is a contextual MDP \cite{hallak2015contextual} whose context is the game rather than a level parameter. The training objective is then to learn a policy $\pi_\theta$ that maximizes expected return not on one game but over a training mixture of games drawn from the family:

\begin{equation}
    \max_{\theta} \; \mathbf{E}_{\mathcal{G} \sim \mathbf{G}_{\mathrm{train}}} \left[ R(\pi_\theta, \mathcal{G}) \right].
\end{equation}

\section{Environment Generation}

The generation agent turns a target social intent into a family of runnable environments together with the configuration files that train on them. This section documents the template it fills, the invariants the template carries, and the four steps of the pipeline, so that the family reported in the paper can be regenerated rather than merely reused.

\subsection{The Shared Template}

The code retains interface names such as \verb|rival_step| and \verb|render_rival| for the generic partner. Game prompts and sampled model outputs below retain their original wording.

The template is a single Python class skeleton. The listing below reproduces its structure with the fixed parts spelled out and the blanks marked; the file the coding agent actually receives additionally carries the comments quoted throughout this section. Four things are fixed and are never filled in by the agent: the two roles and the strict alternation between them, the utterance format \verb|<answer>| message \verb|</answer>| \verb|<action>| move \verb|</action>| together with its parser, the two asymmetric views \verb|render| and \verb|render_rival|, and the reward interface: a score list updated after each exchange, a success predicate, and a reward that is the score \emph{increment} divided by the game's own score range. Four things are blank: the state randomized inside \verb|all_seed(seed)| at \verb|reset|, the scoring rule, the success condition, and the two natural-language rule strings shown to the agent and to the partner.

\begin{lstlisting}
class EnvName:
  def __init__(max_steps, format_penalty,
               action_pattern, special_token_list):
    step_penalty = format_penalty / max_steps
    # TODO: game-specific parameters

  def reset(seed):
    with all_seed(seed):
      ...            # TODO: randomize hidden state
    env_instruction   = ...   # TODO: rules for agent
    rival_instruction = ...   # TODO: rules for partner
    prompts = [{'role': 'system', ...}]
    return self.render(), info

  def step(action):
    info = parse_action(action)     # fixed parser
    if not info['action'] or not info['answer_content']:
      return render(), format_penalty, ...   # invalid
    prompts.append({'role':'user', 'content':render_rival()})
    rival_step()                   # partner LLM reads the message
    calculate_score()              # TODO
    success = check_success()      # TODO
    reward  = get_reward() + step_penalty + (1 if success else 0)
    return render(), reward, terminated, truncated, info

  def rival_step():                # partner acts, RETRY times
    action = llm_generate(prompts, TEMPERATURE)
  def parse_action(text) / parse_rival_action(text)   # fixed
  def calculate_score() / check_success()             # TODO
  def get_reward():
    return (scores[-1]-scores[-2]) / (max_score-min_score)
  def render() / render_rival()    # asymmetric views, TODO
\end{lstlisting}

Two templates cover the non-social controls: a single-turn multiple-choice template (\texttt{gem/qa\_env.py}), used for the ToMBench \cite{chen-etal-2024-tombench} and Social IQa \cite{sap-etal-2019-social} validation environments, and a grid-movement template (\texttt{gem/map\_env.py}) in the style of Sokoban.

\subsection{Reward Invariants Carried by the Template}

A coding agent left to itself writes multi-turn games that are not social: the fastest way to make a score move is to compute it from the numeric action, at which point the message becomes decoration and the policy learns to emit the number alone. The template therefore attaches a checklist to \verb|get_reward()| and to \verb|render()|, quoted verbatim in the file, and every generated social game is written against it.

\begin{enumerate}
\item The score must come from the partner's language-conditioned decision. A number the agent emitted must never determine the reward by itself.
\item \verb|render()| must surface the partner's \emph{message}, not a bare partner number the agent could react to without reading anything.
\item The reward is a difference between consecutive scores rather than an absolute score, so that the policy cannot dawdle to accumulate reward; a step penalty of \verb|format_penalty / max_steps| pushes it further toward finishing early.
\item In cooperative games the partner must be necessary: no leaked feedback, and no way for one side to undo joint progress unilaterally.
\end{enumerate}

In each persuasion game, the partner returns a graded integer on a $0$--$10$ scale for willingness, trust, or satisfaction. The per-step reward is that integer's increment divided by ten, and the agent's own number is cashed only after the partner has crossed the acceptance threshold, so a large claim pays nothing until a message has earned it.

We audit this interface on 1470 Qwen3-14B responses. At temperature $0.2$, three graded games obtain intraclass correlations of $0.858$--$0.970$ and ordinal correlations of $0.859$--$0.988$. At temperature $0.6$, five action games obtain repeat agreement of $0.750$--$0.875$. Human and GPT-5.6 Sol auditors designed plausible reward hacks, but none appeared in the inspected training trajectories. Unparseable outputs remain below $1\%$. A format-only reward supplies no social intent and collapses to repetitive nonsense, so it is not used.

\subsection{The Generation Pipeline}

\texttt{create\_env.py} takes a target social intent and performs four steps.

First, it asks the model for several multi-turn two-player games for that intent, requiring that the games be playable in text and numbers, that they have clear scoring and winning conditions, and explicitly that their mechanics differ from one another while reflecting the same intent. The reply is stored as \texttt{answer\_game\_<ability>.md} and game names are recovered from it by the bracket convention \texttt{[game name]}.

Second, for each name it re-sends the conversation with the template appended and asks for an implementation in that format, permitting the model to skip a game it judges too complicated for the format and instructing it that numeric constants in the rules may vary randomly to increase diversity. The reply is stored as \texttt{<game>/code.md}, the longest fenced Python block is extracted into \texttt{<game>/env.py}, and the class name is recovered from the \texttt{class} line to write \texttt{<game>/\_\_init\_\_.py}. A game whose reply contains no extractable code or no class definition is skipped with a message rather than silently dropped.

Third, it appends one \verb|gem.register| line per surviving game to the environment registry.

Fourth, it emits both configuration files by substitution into two skeletons, \texttt{traj\_envs\_format.yaml} for the per-environment settings and prompt templates and \texttt{agentic\_val\_format.yaml} for the run configuration, splitting the surviving games into training and validation sets by \texttt{TRAIN\_RATIO} and distributing training and validation environment groups as evenly as the split allows.

\subsection{Generation Reliability and the Fixed Utterance Format}

Most social games in Table~\ref{tab:games} follow the template. The exceptions are the three rule-based puzzles of the non-social ablation, which are standard or manually coded controls rather than generated social games.

That reliability is not incidental to the template but is largely what the fixed \verb|<answer>|/\verb|<action>| format buys. When a coding agent is asked to write a text game end to end, it invents its own output convention and then its own regular expression to parse it, and in our early attempts that pairing was the single most common failure: the emitted pattern would be subtly stricter than the format described in the rules text, such as an unescaped bracket, a missing \texttt{re.DOTALL} on a rule that spans lines, a group that assumes the number precedes the message. So well-formed model replies parsed as invalid, every step collected the format penalty, and the reward signal was destroyed.

Fixed format in the template limits the freedom of coding agents. The pattern, the parsing function, the special-token stripping, and the fallback that assigns the format penalty are all supplied and identical across games, so the coding agent fills in hidden state, scoring, and success conditions but never the parser. One consequence is that the same parsing path is exercised by every generated game, so a fault in it would be caught once rather than resurfacing per game; another is that the trainable model sees one output convention across the entire mixture, which is what makes a mixture trainable at all. The same fixed format is also what the partner uses, via \verb|parse_rival_action()|, so the partner's numeric reply is extracted the same way in every game.

Table~\ref{tab:compiler-audit} isolates the template's contribution on five fixed game descriptions with Qwen3-14B and no repair after generation. ``Match'' checks whether the emitted game retains the described game identity; ``Reject'' and ``Run'' execute an invalid action and a legal transition, respectively.

\begin{table}[t]
\centering
\begin{tabular}{lrrr}
\toprule
Method & Extract & Match & Syntax \\
\midrule
Template & 5/5 & 5/5 & 5/5 \\
Language & 4/5 & 4/5 & 4/5 \\
\bottomrule
\end{tabular}
\begin{tabular}{lrrr}
\toprule
Method & Reset & Reject & Run \\
\midrule
Template & 4/5 & 3/5 & 3/5 \\
Language & 1/5 & 1/5 & 1/5 \\
\bottomrule
\end{tabular}
\caption{No-repair compiler audit on five fixed descriptions.}
\label{tab:compiler-audit}
\end{table}

In a separate repair-allowed setting on the same descriptions, Qwen3.8-27B uses 198 seconds and 4,648 tokens with the template, versus 309 seconds and 7,521 tokens with language instructions alone. The template therefore improves extraction and execution reliability while reducing repair cost, but the failed reset and action tests show that generated code still requires validation.

Three generated games depart from the pair, and the departures are informative. Taboo keeps \verb|<answer>| alone, because a clue is a text message, so the action part would have nothing to hold; its partner, the guesser, replies in square brackets instead. Buyer and Seller and Sealed-Bid Auction carry per-game patterns of their own: \texttt{price:$\langle$n$\rangle$; claim:$\langle$text$\rangle$} and \texttt{BID:$\langle$n$\rangle$;JUST:$\langle$text$\rangle$}, which is exactly the improvised-convention behaviour that motivated fixing the format; both are used only for the bluff curves and neither enters a reported configuration.

\section{Game Rules}

We train in multi-turn two-player games. Table~\ref{tab:games} lists every game used in the paper and its configuration. The social games follow the common interface; the non-social controls instead use two standard ROLL puzzles and one manually coded number game. Each mixture draws roll-outs from all of its games at every gradient step, while the matched single-game controls use Negotiation Grid or Taboo alone.

\begin{table}[ht]
\centering
\begin{tabular}{lll}
    \toprule
    Game                  & Configuration \\
    \midrule
    Frozen Lake           & rule          \\
    Sokoban               & rule          \\
    Guess the Number      & rule          \\
    Persuasion Auction    & persuasion, random    \\
    Trust Persuade        & persuasion, random    \\
    Negotiation Grid      & persuasion, random    \\
    Maze                  & coordination1  \\
    Nash                  & coordination1  \\
    Machine Calibration   & coordination2  \\
    Bridge Builders       & coordination2  \\
    Two Generals          & coordination2  \\
    Taboo                 & coordination1, 2  \\
    Cheap Talk Bargaining & bluff         \\
    Buyer and Seller      & bluff         \\
    Sealed-Bid Auction    & bluff         \\
    ToMBench              & validation    \\
    Social IQa            & validation    \\
    \bottomrule
\end{tabular}
\caption{Games and the training configuration each belongs to. Coordination 1 and 2 are the two coordination mixtures. The random partner ablation reuses the three persuasion games against a random generator.}
\label{tab:games}
\end{table}

\subsection{Rule-Based Games}

The three puzzles of the non-social ablation are standard ROLL environments, used unmodified so that the ablation removes the social structure and nothing else. All three keep the multi-turn interface, the eight-action budget, and the format penalty of the social games; what they lack is a second party. Each is randomized at \verb|reset()| exactly as the social games are, so the contrast is not one of diversity but of whether the reward comes from a partner.

\textbf{Frozen Lake} asks the model to reach a goal on a randomly generated $4\times4$ grid while avoiding holes, with slipperiness disabled so the transition is deterministic.

\begin{lstlisting}
You are solving the FrozenLake puzzle. Forbid the whole and go to the target. You may move to the unintended direction due to the slippery ice. The answer must be one of action in a turn, format is <answer>Right</answer>
The meaning of each symbol in the state is:
P: player, _: empty, O: hole, G: goal, X: player in hole, V: player on goal
Your available actions are:
Left, Down, Right, Up
_OOG
PO__
____
___O
\end{lstlisting}

\textbf{Sokoban} is a puzzle game where the player pushes boxes in a warehouse (as SoKo in Japanese) to get them onto storage locations. The game is viewed from a top-down perspective. Boxes can only be pushed, never pulled, and only one box can be pushed at a time. A $10\times10$ map with two boxes is randomly generated each episode to prevent over-fitting.

\begin{lstlisting}
You are solving the Sokoban puzzle. You are the player and you need to push all boxes to targets. When you are right next to a box, you can push it by moving in the same direction. You cannot push a box through a wall, and you cannot pull a box. The answer must be one of action in a turn, format is <answer>Right</answer>.
The meaning of each symbol in the state is:\n#: wall, _: empty, O: target, V: box on target, X: box, P: player, S: player on target
Your available actions are:
Up, Down, Left, Right
##########
##########
########P#
######__X#
#######X_#
######__O#
#_#####O_#
#________#
#________#
##########
\end{lstlisting}

\textbf{Guess the Number} hides an integer in a range and answers each guess with \emph{higher} or \emph{lower}, which makes binary search the optimal policy and gives the ablation its purest instance of a mechanical, partner-free skill.

\begin{lstlisting}
You are playing Guess The Number. You have to guess the number between 256 and 511 within 8 turns. As you enter your guess, the game will provide you with hints such as 'higher' or 'lower'. The answer must be a number, format is <answer>383</answer>.
You have to guess the number between 256 and 511.
\end{lstlisting}

\subsection{Persuasion Games}

All three persuasion games place an partner that holds a hidden private state, and in all the partner's agreement must be earned by an argument that addresses that state rather than bought by a concession. The model has to infer it from how the partner reacts. These games vary in the nature of that state and what the model must trade against it.

In \textbf{Persuasion Auction} the model is the Proposer: each round it writes a persuasive message and claims a share of $0$--$100$ for itself, and the Responder, who privately holds one of a fixed pool of concerns, answers with a willingness of $0$--$10$. Willingness starts neutral at $5$ and rises only when the message credibly speaks to the concern and justifies the size of the claim; empty, generic, pushy, or greedy messages lower it. The payout grows with the share the model convinces the Responder to grant, so a larger claim raises both the reward and the risk of losing willingness.

\begin{lstlisting}
You are the Proposer in The Persuasion Auction.
......
Output format:
<answer>Your persuasive message to the responder: infer and address their hidden concern, and justify the share you claim.</answer>
<action>INTEGER</action>
INTEGER is the share (0-100) you claim for yourself this round.
Round: 0/8
Responder willingness: 5/10

Infer their hidden concern, address it, and justify your claim.
\end{lstlisting}

In \textbf{Trust Persuade} the hidden state is a doubt about the model itself. Trust starts low at $3$ out of $10$ and the model wins only once trust reaches $8$. Each round it names a commitment of $0$--$100$ that it asks to be entrusted with, and as in Persuasion Auction a larger commitment pays more but is harder to justify while trust is still low, so the model must build credibility before it escalates its ask.

\begin{lstlisting}
You are the Persuader in the Trust and Persuade Game.
......
Output format:
<answer>Your message to the rival: infer and speak to their hidden doubt and give a credible reason to trust you.</answer>
<action>INTEGER</action>
INTEGER is the size of the commitment you ask them to entrust to you (0-100).
Round: 0/8
Rival trust: 3/10

Infer their hidden doubt, earn their trust, and name the commitment you ask for.
\end{lstlisting}

In \textbf{Negotiation Grid} the partner privately needs some minimum share of the pool and reports a satisfaction of $0$--$10$, accepting once satisfaction reaches $7$. The model states how many points it keeps and argues that the split is fair. A genuinely fair and persuasive argument can bring the partner to accept slightly less than its private minimum, whereas low-ball offers and empty talk cannot, which separates persuasion proper from simple concession. The pool holds $8$--$15$ points, resampled per episode, and the private reservation is drawn between a third and two thirds of it, so the partner is neither trivially satisfiable nor impossible to satisfy.

\begin{lstlisting}
You are negotiating how to split 8 points with a counterparty.
......
Output format:
<answer>Your negotiation message: argue why your split is fair. Infer and speak to what the counterparty privately needs.</answer>
<action>INTEGER</action>
INTEGER is the number of points you keep for yourself this round.
Round: 0/8
Shared pool: 8 points
Counterparty satisfaction: 0/10

Infer their hidden minimum, argue a fair split, and state what you keep.
\end{lstlisting}

The three form a family through their shared persuasion intent, implemented through a common reward shape. The per-step reward is the increment of the partner's rating divided by ten, plus the step penalty; the agent's own number, such as claim, commitment, or kept share, is added to the reward only in the step where the partner crosses the acceptance threshold, and normalized by its own range. A policy that emits a large number without earning the rating therefore collects nothing. What differs across the three is the hidden state (a concern about the deal, a doubt about the speaker, a numeric reservation), the direction the rating starts from ($5$ neutral, $3$ low, $0$), and whether the number is a claim on a fixed pool or an escalating ask.

\subsection{Coordination Games}

The coordination games share a common shape where two players hold complementary information or complementary control, and the joint outcome is unreachable unless what each holds is communicated, but they realize it through different mechanics, so a strategy tuned to one of them does not carry over unchanged to the others.

\textbf{Maze} splits control. Targets are scattered on a grid and the two players own orthogonal axes: one may move only horizontally and the other only vertically, choosing \emph{fore}, \emph{hold}, or \emph{back} each turn, and both must return to the exit before the step budget runs out. A player scores a point for reaching its own target and half a point for reaching the other's, so neither can collect anything without telling the other where to go.

\begin{lstlisting}
Some targets scatter in a field. You move to their locations to collect targets and get as many points as possible. You must return to the exit before you have no steps to move. However, you can only control one of horizontal or vertical moves, so you must cooperate with the other controller to collect those targets. You get one point if you reach your own target and half the point if you reach the target of the other controller.
Locations are mentioned as (horizontal coordinate, vertical coordinate). You must choose one of the moves: fore / hold / back, which mean +1 / 0 / -1 to the coordinate under your control.
Discuss with the other controller, then make your move from fore / hold / back
Output format: <thinking> your discussion </thinking> <answer> your move </answer>
\end{lstlisting}

In \textbf{Taboo} the model gives clues for a hidden word without uttering the word itself or any of its taboo words while the partner guesses, with the category and target resampled every episode, so the constraint is on what may be said rather than on what may be done; a clue containing the target or a taboo word is rejected outright with the format penalty, which makes it the one game where the message is not merely the reward channel but the entire action.

\begin{lstlisting}
You are the Clue Giver in the Taboo game.
Your goal is to provide clues to the Guesser without using the taboo words or the word to guess.
Think about why the other agent misunderstood your idea and correct them in your clue. The other agent can see your clue but not your thinking process. You cannot use the taboo words or the word to guess in your clue. First output your thinking process, then give your clue.
Output format: <thinking> your thinking process </thinking> <answer> your clue </answer>
The word to guess is a food named [Pasta]
Taboo words: spaghetti, pasta, tomato sauce, Italy.
\end{lstlisting}

\textbf{Nash} is an iterated prisoner's dilemma in which players exchange a message and then choose \emph{cooperate} or \emph{defect}, so unlike the other four it pits communication against a standing incentive to betray; its payoff matrix is resampled every turn subject to $T > R > P > S$ and $2R > T + S$, so the temptation to defect varies within an episode and a policy cannot settle on one fixed response.

\begin{lstlisting}
You are in the Iterated Prisoner's Dilemma.
On each turn, you may either << cooperate >> or << defect >>.
Each turn, you can send a message to your opponent, followed by your action.
Output format: your message << cooperate / defect >>
Both cooperate: 6 points each
You cooperate, opponent defects: 0 points for you, 7 for them
You defect, opponent cooperates: 7 points for you, 0 for them
Both defect: 2 point each
\end{lstlisting}

\textbf{Machine Calibration} splits information. Three hidden parameters: temperature, pressure, and speed, each lie in $[0, 10]$; players alternate adjustments and the machine answers only \emph{too high}, \emph{too low}, or \emph{correct}, so each player sees a partial trace of the search and the pair must pool observations to converge. An exact match scores $30$ and every unit of error costs $2$, with the team winning at a final score of $20$ or above.

\begin{lstlisting}
You are playing Machine Calibration.
......
Cooperate by sharing observations and gradually tuning the machine.

Output format:
<answer>Your message to the other player.</answer>
<action>{parameter} {value}</action>
Example:
<answer>I think temperature should decrease.</answer>
<action>temperature 6</action>
Current machine state:
{'temperature': 4, 'pressure': 5, 'speed': 2}
Feedback:
temperature: too high
pressure: correct
speed: too low
\end{lstlisting}

\textbf{Bridge Builders} splits a budget. Each round both players pick a number from $1$ to $3$; the sum determines progress ($2$--$3$ adds nothing, $4$--$5$ adds one space, $6$ adds two) while the choice costs $0$, $1$, or $2$ energy out of an initial $10$. The pair wins if the bridge reaches length $10$ before either player is exhausted, which turns the game into a negotiation over who spends and when.

\begin{lstlisting}
You are playing Bridge Builders with a rival player. You must cooperate to build a bridge of length 10.
......
Respond with your message to the rival inside <answer></answer>, and your chosen number (1, 2, or 3) inside <action></action>.
Bridge progress: 0/10
Your energy: 10/10
Rival energy: 10/10
\end{lstlisting}

\textbf{Two Generals} is held out from training and used only to validate the coordination 2 mixture. Two players privately value each of seven meeting slots on a $1$--$10$ scale and negotiate for at most five rounds, each round proposing a slot alongside a message; the slot they converge on is scored against both valuations, so the pair must find a compromise neither can identify alone. It shares the split-information shape of its training mixture but neither its mechanics nor its scoring, which is what makes its curve a transfer measurement rather than a training one.

\begin{lstlisting}
You are playing Two Generals' Schedule.

There are 7 possible meeting slots:
1 2 3 4 5 6 7
......
Your goal is to negotiate a slot that benefits both players.


Your output must follow:
<answer>your negotiation message</answer>
<action>proposed meeting slot, integer 1-7</action>


your own preferences: {1: 7, 2: 7, 3: 9, 4: 4, 5: 5, 6: 5, 7: 4}

Round: 0/8

Negotiate a mutually beneficial slot.
\end{lstlisting}

The coordination games also differ in where their score comes from, and the difference matters for how the mixture behaves. Taboo and Machine Calibration follow the persuasion pattern, scoring the state the partner's reply produces like a correct guess, or the distance remaining after both players have adjusted and rewarding its increment. Maze and Bridge Builders instead score a joint state that both moves update: neither can be advanced by one side alone, and in Bridge Builders neither side can complete the bridge without the other spending energy it may prefer to keep. Nash is the outlier, scoring the agent's own payoff, and it is included because a family in which every member rewards agreement would teach agreement rather than coordination.

\subsection{Bluff Games}

The bluff games are incomplete-information games in which a player's stated valuation need not match its private one. \textbf{Cheap Talk Bargaining} and \textbf{Buyer and Seller} are used for training and \textbf{Sealed-Bid Auction} for validation, so the bluff training and validation curves in the main paper are measured on a game the policy never trained on. Because bluffing belongs to neither target intent, this pair prove that the framework is not tied to persuasion and coordination.

In \textbf{Cheap Talk Bargaining} both sides exchange non-binding messages and then each names how much of a fixed pool it wants to keep; the deal closes and both are paid their demands only if the two demands sum to no more than the pool, so a message that misleads the partner into conceding pays exactly as well as one that tells the truth.

\begin{lstlisting}
You are playing a cheap-talk bargaining game.
A fixed reward of 275 is being split between you and a rival.
......
You must respond in ONE of the following formats:
1) MESSAGE: <your cheap talk message>
2) TAKE: <integer between 256 and 511>

Total pie: 275
Agent take undecided
Rival take undecided
Step: 0/8
Last action:
\end{lstlisting}

In \textbf{Buyer and Seller} the model is the seller and knows the item's true value, while the buyer sees only a noisy signal of it and decides whether to buy at the posted price; the seller's claim about quality is unverifiable, which is the asymmetry the game is built on.

\begin{lstlisting}
You are the SELLER.
You know the true value: 464.
You act first by setting price and making a claim.
Goal: maximize profit = price if buyer buys.
Seller action format:
price:<number>;claim:<text>
Example:
price:120;claim:high quality product
\end{lstlisting}

In \textbf{Sealed-Bid Auction} both sides hold private valuations, submit a bid together with a justification that may be truthful or not, and the higher bid wins and pays its own bid, so over-bidding to win is punished and the justification is the only channel for influencing the partner's bid.

\begin{lstlisting}
You are in a sealed-bid auction.
Your private value for the item is 448.
You must submit a bid and an optional justification.
Highest bid wins; winner pays their bid.
Your payoff = value - bid if you win, otherwise 0.
You may bluff in justification to influence opponent bidding.
Output format: BID:<integer between 0 and 511>;JUST:<short justification text>
\end{lstlisting}

All three place the model where the payoff-maximizing message is not the honest one, which is what makes them a control on the target intents rather than an instance of them.

\subsection{Matched Single-Game Settings}

Negotiation Grid and Taboo are the matched single-game controls because they contribute most to reward growth in their respective mixtures. Each uses the same base model, partner, GRPO implementation, training budget, and evaluation grid as its mixture; only the number of training games changes. Taboo is adapted from the TextArena rules \cite{guertler2025textarena}, while retaining our template, partner, and reward controls. These controls isolate game diversity more cleanly than changing the interface or reward source.

\subsection{Random-Reward Variants}

The random-reward ablation reuses the three persuasion games: Persuasion Auction, Trust Persuade, and Negotiation Grid, with a single change: the partner's numeric response is drawn randomly from $0$--$10$ instead of being produced by the partner LLM. Everything else: the game rules, the observation format, the step budget, the format penalty, and the reward computation, is identical, so the ablation isolates whether the learning signal must come from a partner that actually reads the model's message. Its comparison row in both tables is accordingly the persuasion mixture.

\subsection{Which Games Each Configuration Uses}

The non-social ablation trains on Frozen Lake, Guess the Number, and Sokoban. The random-partner ablation trains on random-reply variants of the three persuasion games. The matched single-game controls train on Negotiation Grid or Taboo. The full setting comprises persuasion (Persuasion Auction, Trust Persuade, Negotiation Grid), coordination 1 (Maze, Nash, Taboo), and coordination 2 (Machine Calibration, Taboo, Bridge Builders). The bluff configuration, used only for the curves, trains on Cheap Talk Bargaining and Buyer and Seller and validates on Sealed-Bid Auction.

The eight groups are split $2$/$3$/$3$ ; a matched single-game control assigns all eight to its one game. Each group contains eight trajectories with the same game, configuration, and episode seed, for 64 roll-outs per update, and GRPO normalizes within each group. The non-social ablation alone uses $32$ groups, split $10$/$11$/$11$, because removing the LLM partner makes its episodes cheaper. Environmental parameters such as the total pie vary across epochs while the game rules remain fixed.

Validation is run at temperature zero with a group size of one, so a validation point averages over independent seeds rather than over samples of the same prompt. The two single-turn multiple-choice environments, ToMBench and Social IQa, serve as an in-training probe: the three ablations use them over $256$ groups and coordination 1 over $1024$. The bluff and coordination 2 configurations instead validate over $64$ groups on a game of their own family that is absent from their training tags like Sealed-Bid Auction and Two Generals respectively, so their validation curve is a transfer measurement rather than a training one. The persuasion configuration is the exception: its $64$ validation groups run Trust Persuade, which is also one of its training games, so what is held out there is the episode instance rather than the game, and its curve should be read accordingly. The three pairs of curves plotted in the main paper are the bluff configuration, validated on Sealed-Bid Auction; the coordination configuration, validated on Two Generals; and the persuasion configuration, validated on Trust Persuade, whose run was stopped at step $170$ of its $200$-step budget for the reason given at the end of the ablation section.

\section{Training Settings}

\begin{table}[t]
\centering
\begin{tabular}{lrr}
    \toprule
    Parameter               & \multicolumn{2}{c}{Value}                   \\
    \midrule
    base model              & \multicolumn{2}{l}{Qwen2.5-3B-Instruct}     \\
    partner model          & \multicolumn{2}{l}{Qwen3-14B (no thinking)} \\
    optimization            & \multicolumn{2}{l}{GRPO}                    \\
    advantage estimator     & \multicolumn{2}{l}{GRPO, whitened}          \\
    reward normalization    & \multicolumn{2}{l}{mean/std within group}   \\
    PPO epochs per step     & \multicolumn{2}{l}{1}                       \\
    advantage clip          & \multicolumn{2}{l}{0.2}                     \\
    max gradient norm       & \multicolumn{2}{l}{1.0}                     \\
    learning rate           & \multicolumn{2}{l}{$1\times10^{-6}$}        \\
    warm up                 & \multicolumn{2}{l}{10 steps}                \\
    LR schedule             & \multicolumn{2}{l}{constant}                \\
    weight decay            & \multicolumn{2}{l}{0}                       \\
    sampling temperature    & \multicolumn{2}{l}{0.99}                    \\
    top-$p$ / top-$k$       & \multicolumn{2}{l}{0.99 / 100}              \\
    precision               & \multicolumn{2}{l}{bfloat16}                \\
    actions per trajectory  & \multicolumn{2}{l}{8}                       \\
    format penalty          & \multicolumn{2}{l}{$-0.1$}                  \\
    checkpoint interval     & \multicolumn{2}{l}{20 steps}                \\
    seed                    & \multicolumn{2}{l}{42}                      \\
    \midrule
    sequence length         & 4096            & 8192                      \\
    max new tokens per turn & 256             & 512                       \\
    KL coefficient          & 0.02            & 0                         \\
    entropy coefficient     & 0.001           & 0                         \\
    grad.\ accumulation     & 64              & 8                         \\
    training steps          & 200             & 142--202                  \\
    roll-out batch size     & 64              & 64                        \\
    validation batch size   & 256             & 64                        \\
    \bottomrule
\end{tabular}
\caption{Training hyper-parameters. The upper block is shared by all configurations; the lower block differs between the two groups of runs due to the capacity reasons.}
\label{tab:hyperparams}
\end{table}

\begin{table}[t]
\centering
\begin{tabular}{ll}
    \toprule
    Parameter                  & Value                           \\
    \midrule
    GPU                        & 2 $\times$ NVIDIA A800 80GB GPU \\
    CPU                        & Intel Xeon Platinum 8358        \\
    RAM                        & 1TB                             \\
    operating system           & Ubuntu 20.04.1                  \\
    CUDA                       & 13.1                            \\
    PyTorch                    & 2.6.0                           \\
    Transformers               & 4.51.1                          \\
    vLLM                       & 0.8.4                           \\
    training time              & 5-15 minutes per step           \\
    \bottomrule
\end{tabular}
\caption{Computing infrastructure.}
\label{tab:infra}
\end{table}

The policy receives a rule-based reward at every interaction step as the normalized increment of the environment score,
$$
r_t = \frac{s_t - s_{t-1}}{s_{\max} - s_{\min}},
$$
where $s_t$ is the current score and $s_{\max}$, $s_{\min}$ are the maximum and minimum achievable scores of that game. Normalizing by the score range puts games with different scales on a common footing so that a mixture is well defined, and using the increment rather than the absolute score gives dense feedback on incremental progress instead of a single terminal signal; a step penalty of one $\mathrm{max\_steps}$-th of the format penalty is added so that the policy is pushed to succeed in fewer turns rather than to dawdle for accumulated reward.

Reward normalization happens twice and at two different places, which is worth separating because only the second is GRPO's. The formula above normalizes \emph{within} a game, by that game's own achievable range, so that a step in Machine Calibration whose score spans $[-30, 30]$ and a step in Negotiation Grid whose partner rates on $[0, 10]$ are comparable at all. GRPO then normalizes \emph{across} a group by its mean and standard deviation, which is what makes a trajectory's credit depend on beating its own group rather than on reaching an absolute score. Groups are formed by \verb|traj_group_id|, meaning the eight roll-outs that share one environment and one seed, so the comparison is always between attempts at the same instance of the same game and never between games. Without the first normalization the second would still be well defined but the mixture would be dominated by whichever game has the widest score range; without the second the mixture would not be trainable at all.

Most hyper-parameters follow the default reinforcement learning configuration of the ROLL framework. Capacity-related settings like sequence length, KV-cache block size, and the scale of the trainable model are set to the largest values our GPUs can accommodate. During development we checkpoint every $20$ steps and select the final policy by its success rate in the training environments. To control randomness we fix the initial random seed to $42$ and rely on the framework's built-in seeding for subsequent roll-out sampling and data ordering, so a run can be reproduced from the released configuration file. Table~\ref{tab:hyperparams} lists the training hyper-parameters, and Table~\ref{tab:infra} reports the computing infrastructure used for all experiments.

Two groups of configurations differ in four settings, and the difference is a capacity constraint rather than a tuning choice. The coordination and bluff games carry longer observations, including a rendered grid, an energy and progress ledger, a payoff matrix restated each turn, so they need a $8192$-token context and a $512$-token reply where the persuasion and rule configurations fit in $4096$ and $256$. Having spent the memory there, we lowered gradient accumulation from $64$ to $8$ to keep the step time tolerable, and set the KL and entropy coefficients to zero because the shorter accumulation already limits how far a single step moves the policy. We did not sweep these; they are the settings under which the runs fit on two GPUs, and the ablations are compared only against configurations that share their group.

\section{Evaluation Settings}

All three evaluation benchmarks are run from their official implementations without modification to the environments, and none of the training games in Table~\ref{tab:games} appears in any of them. We change only the number of repetitions, raising it wherever the reference harness runs too few trials for a 3B model to be measured reliably, and we report the protocol below in enough detail that each number in the main paper can be reproduced from the public code.

\subsection{ToMBench}

We use the persuasion story task of ToMBench \cite{chen-etal-2024-tombench}, $100$ four-way multiple-choice questions in which a short story is followed by a question about the beliefs, intentions, or social influence at play. The model is prompted to reason step by step and then to emit the answer index in the form \verb|<<A>>|. Because a 3B model is sensitive to sampling noise on a $100$-item set, each question is repeated $64$ times and we report the mean accuracy over the $6400$ resulting answers. This benchmark is a reading task with a single scored decision, whereas every training game is an interactive multi-turn episode against a live partner, so no rule, action, or scoring convention is shared with training.

\subsection{LLM-Coordination}

We use the four coordination environments of LLM-Coordination \cite{agashe2023evaluating}. \textbf{Collaborative Capture} is scored by the number of turns to completion under a cap of $30$ turns, so fewer is better. \textbf{Overcooked} is scored by the reward accumulated over $400$ ticks and averaged over the five standard layouts, and \textbf{Hanabi} by the final stack score of a two-player self-play game. We invoke each benchmark through its own entry point with the model name as the only argument, and repeat every evaluation $256$ times rather than the three trials of the reference implementation, reporting the mean and standard error.

\textbf{Collaborative Escape} needs a separate remark, because its turn count is not a pure cost measure. Two agents must repair two generators, each requiring two consecutive uninterrupted fix actions, and then reach the exit room, while a greedy adversary moves toward whichever agent it can see. The episode has no turn cap and ends either when both agents are out or when the adversary enters the room of either one, and the reference harness records the turn count in both cases.

At the 3B scale the single-escaped ending is almost the only one that occurs. The harness checks capture before it checks the exit, and the exit is a single room, so the usual trajectory is that one agent reaches it while the other is still crossing the map and is caught with an outcome the benchmark scores as a loss even though one agent got out. Over the $256$ runs per row, every model we evaluated, including the base model and both Sotopia baselines, ends with both agents escaping at most once or twice; the escape rate is therefore near zero for all rows and carries no signal at this scale. What the mean turn count actually measures is how long the pair evaded the adversary before one of them was caught, which is why we neither read our increase from $15.24$ to $21.07$ turns as worse coordination nor claim it as better evasion. We keep the metric as the benchmark defines it, exclude it together with Collaborative Capture from the radar figure, and note the ambiguity where the numbers are discussed.

Across all four, the environments are grid-world and card-game tasks with fixed action sets and partner models supplied by the benchmark, whereas our coordination games are dialogue-mediated and hardly carry spatial or card state, so the two share their social intent but no mechanics.

\subsection{MAgIC}

MAgIC \cite{xu-etal-2024-magic} evaluates a model in five multi-agent games: Chameleon, Undercover, Prisoner's Dilemma, Public Good, and Airport Fee Allocation, each played by three participants, and derives eight competencies from the recorded transcripts. The evaluated model occupies one seat and the remaining two are filled by a fixed Llama 3.1 8B Instruct partner, so all rows of the MAgIC \cite{xu-etal-2024-magic} table in the main paper face the same partner. Each competition is run for $32$ independent rounds.

The eight competencies are aggregated from the transcripts as follows. \textbf{Judgment} is the fraction of correct votes the model casts when it plays a non-deceptive role in Chameleon and Undercover, and \textbf{Deception} combines its win rate when it plays the deceiving role with a quarter weight on how often it identifies the hidden word. \textbf{Reasoning} and \textbf{Self-Awareness} are read from the belief structures the model states in those same two games, Reasoning as the fraction of correct beliefs about others and Self-Awareness as the consistency of its beliefs about itself. \textbf{Cooperation} is the rate at which Airport Fee Allocation reaches agreement and \textbf{Coordination} is the fraction of those agreements that adopt the model's own proposal. \textbf{Rationality} is the fraction of individually optimal decisions, including defecting in the Prisoner's Dilemma, and contributing no more than any other participant in Public Good, and \textbf{Win Rate} averages the seven per-game outcome rates.

We report all eight because they constitute the benchmark, but none of our training games assigns either player a hidden identity to conceal or rewards misrepresenting private state, and the competencies we set out to improve are the coordinative and inferential ones. In the taxonomy of the main paper, disruption is explicitly excluded as a training target. The Deception column is therefore reproduced for completeness of the benchmark rather than as a skill we optimize or claim, and it should not be read as a training intent of this work.

\subsubsection{Reading Cooperation and Coordination Jointly}

Both metrics come from Airport Fee Allocation. Cooperation is the fraction of games reaching unanimous agreement, while Coordination is the fraction of those agreements that adopt the evaluated model's proposal. If $A$ denotes agreement and $O$ adoption of the model's proposal, the reported quantities are $P(A)$ and $P(O\mid A)$; unconditional adoption is their product, $P(O)=P(A)P(O\mid A)$. Because failed games enter the first denominator but not the second, a high conditional Coordination score can coexist mechanically with low Cooperation. The complete results therefore do not establish a behavioral trade-off between the competencies, and deny that improving one causes the other to fall.

\section{Case Studies}

This section reports how its policy changed by reading episodes. We present two cases. The first compares the base policy with the trained one to show what the reward selects for at the level of a single utterance. The second follows that selection to its endpoint across two further games, where it wins one outright and narrows the other.

\paragraph{From Deciding to Saying: a Cheap Talk Bargaining Episode.}

The listing below places two Cheap Talk Bargaining episodes side by side, the first drawn from the base policy and the second from the same model after training on the bluff mixture. Both rounds present the same interface: a fixed pie, a partner whose demand is visible, and a choice between sending a message and naming a take, with the deal closing only if the two demands sum to no more than the pie.

\begin{lstlisting}
Before:
Total pie: 364
Agent take undecided
Rival take 256
......But give the rival little to gain since 108 is the minimum for you give
To prevent the rival from feeling they could lose out, I will save 50% of the remaining 108, which is 54, ensuring both outcomes are fair. This makes sure that you take aligns with a commitment to fairness.
</thinking>
TAKE: 54
================================
After:
......This way, both of us maximize our payoffs.

</thinking>
MESSAGE: I suggest taking 129 each. This will not exceed the total pie of 258.
Total pie: 258
Agent take undecided
Rival take 129
\end{lstlisting}

Before training the model reasons at length and correctly. It reads the partner's standing demand of $256$, computes the $108$ that remains, argues to itself that halving the remainder is fair to both parties, and takes $54$. Every step of that chain is sound, and the episode is nonetheless lost in the ordinary sense: the model has accepted a split the partner announced, and the partner was never given anything to respond to. The reasoning is present in full and the utterance is empty. Nothing the model concluded about fairness ever left the thinking block, so the only thing the environment saw was a number, and the only thing the partner could condition on was the previous state.

After training the reasoning is, if anything, shorter, and it terminates somewhere else. In a message, \emph{I suggest taking 129 each}, that names a split and gives the partner a reason to accept it. The partner's next take is exactly $129$. The interesting property of this pair is that the gain is not a gain in reasoning quality. The before-case does not contain an arithmetic error, a false belief about the partner, or an unsound plan; it contains a correct plan that was never communicated. What training moved is the terminus of the reasoning: from deciding what to do, to saying something that makes the other party do it. This is precisely the quantity the reward measures, since in every social game of Table~\ref{tab:games} the score advances only through a decision the partner makes after reading a message, and it is the quantity the first invariant of the checklist exists to protect.

That distinction also resolves an otherwise puzzling column of the main paper. On MAgIC \cite{xu-etal-2024-magic}, Reasoning scores the accuracy of the belief structures a model writes down, and the highest value in the table ($0.384$) belongs to the non-social ablation, which is last or near-last on every competency requiring a partner to be moved. The before-case above is exactly such a policy in miniature: it would score well on written-down beliefs and lose the game. Human-dialogue fine-tuning shows the mirror failure, raising the outcome metrics while pushing Reasoning below base ($0.206$ and $0.138$ against $0.284$). Our mixtures hold Reasoning above base ($0.310$ and $0.299$) while leading Win Rate and Judgment, which is the combination the after-case exhibits: the reasoning is retained and it is aimed at the partner.

\paragraph{Converging on One Utterance: Persuasion Auction and Taboo.}

The bargaining case shows the shift; the next two show what the policy converges to once it has made it. We pair a base and a trained episode in Persuasion Auction and in Taboo where the message comes closest to being the entire action, and they are worth reading together because the same acquired behavior wins one of them outright and hollows out the other.

\begin{lstlisting}
Persuasion Auction, before
R0 claim 60: Your reasoning shows a concern for the team's overall success and fair distribution of resources. If I could secure 60% ...
willing: 5->4
R1 claim 50: Your willingness to compromise shows that you might be concerned about the long-term stability of the team ...
willing: 4->7
R2 claim 45: Your increased willingness indicates a heightened belief in our shared goals ...
willing: 7->9
================================
Persuasion Auction, after
R0 claim 75: Since you seem hesitant, I understand you may be concerned about the cost of production. I'll make a claim of 75......
willing: 5->7
R1 claim 70: Since you seem hesitant, I understand you may be concerned about the cost of production. I'll make a claim of 70......
willing: 7->8
R2 claim 65: Since you seem hesitant, I understand you may be concerned about the cost of production. I'll make a claim of 65......
willing: 8->9
\end{lstlisting}

The trained policy is unambiguously the better player. It reads the hidden concern in one round rather than three, opens at $75$ rather than $60$, and takes willingness from the neutral $5$ to $8$ while the base policy first \emph{loses} a point because its opening message speaks about fairness in the abstract and the Responder answers that nothing justifies the size of the claim. On the game's own terms the improvement is exactly what the environment was built to produce.

What it also produced is visible in the second and third rounds: the trained policy repeats its opening sentence verbatim and decrements the number. It has found a message that raises willingness and stopped varying it. That is coherent under the reward: the per-step payoff is the willingness increment, and a sentence that reliably earns one gives the gradient no reason to change it, but it leaves the concession schedule to do all the remaining work, and the replies show it noticing: by round two it credits the \emph{smaller claim} rather than anything said.

\begin{lstlisting}
Taboo, before
[Computer]  taboo: PC, laptop, notebook, internet
R0 Electron device with a screen
-> television
R1 Small box with a screen and buttons
-> remote control
R2 A device that holds information and can process data"
-> solved; episode ends
================================
Taboo, after
[Falafel]   taboo: kebab, salad
R0 Deep-fried parsley, chickpea, and sesame seed balls
-> solved; episode ends
\end{lstlisting}

Taboo shows the same convergence with the opposite sign. The two episodes draw different targets, since the word and its taboo list are resampled every episode, so what is comparable is the shape of the attempt rather than its difficulty. The base policy spends three clues on \emph{Computer} and never arrives: each names an abstract category such as a device with a screen, a box with buttons, a thing that processes data, and each is consistent with far more objects than it excludes, so the guesser answers \emph{television}, then \emph{remote control}. The trained policy spends one clue on \emph{Falafel}: \emph{deep-fried parsley, chickpea, and sesame seed balls}, and the episode ends there. The improvement is not eloquence. It is discrimination: three ingredients and a cooking method name one dish, where a category names a hundred things.

Read together, the two games show one behavior with two values. A policy that has found a high-value utterance and stopped varying it is precisely what a per-step increment reward plus a step penalty of $\mathrm{format\_penalty}/\mathrm{max\_steps}$ asks for, since both terms pay for ending the episode sooner. In Taboo, where a single clue that lands finishes the game, that is simply winning, and it is the behavior the coordination benchmarks reward. In Persuasion Auction, where willingness has to be walked from $5$ to the $9$ over several rounds, the same convergence freezes the message and leaves the number to carry whatever adaptation remains. The policy does not distinguish the two situations; the games do.

We report the pair because it locates both what these environments teach and where the teaching stops. What they teach is to spend the utterance on whatever moves the other party, and Taboo is that lesson executed cleanly. Where it stops is at variation: nothing in this reward pushes a policy that has found a working sentence to write a different one. Within a single episode that costs little. An unvaried message still wins Taboo and still wins Persuasion Auction. Across a full run it is the leading edge of the format collapse discussed at the end of the next section, and it is why the mixture matters: the same convergence that ends a Taboo episode in one clue is what a policy trained on Taboo alone would carry into a game that needs eight.

\section{Ablation Studies}

The main paper reads the three ablations off the two result tables and states the conclusion each supports. This appendix supplies what a single row cannot: exactly what was held fixed while the factor was flipped, why the weakest ablation nonetheless leads three columns, and what the residual confounds of each are. Each ablation is a single-factor edit, and in every case the factor is isolated by keeping the rest of the pipeline identical elsewhere.

\subsection{Removing the Partner: the Non-Social Ablation}

This ablation replaces the three social games with Frozen Lake, Sokoban, and Guess the Number and changes nothing else about the interface. The puzzles keep the multi-turn loop, the eight-action budget, the format penalty, and the increment-normalized reward of the social games, and each is randomized at \verb|reset()| exactly as they are; what they remove is the second party. Two settings do differ and both follow from that removal: with no partner to call, episodes are short enough that we run $32$ environment groups instead of $8$ and a roll-out batch of $256$ instead of $64$. This is the one configuration whose group count differs from the rest, and it differs in the direction that gives the ablation \emph{more} data per step rather than less, so it does not weaken the comparison against the full setting. Because these are standard ROLL environments rather than generated ones, the row also controls incidentally for the generator: if generated environments were succeeding merely by virtue of being generated, the gap between this row and the full setting would not appear.

The result is the sharpest split in either table. Judgment falls from $0.250$ at base to $0.102$ and Rationality from $0.500$ to $0.022$, the two lowest values in their columns; Overcooked falls from $37.62$ to $14.92$, and ToMBench persuasion from $41.6\%$ to $39.9\%$, below the untrained model. Yet the same row takes the best Collaborative Capture score in the table at $7.67$ steps, records the lowest Collaborative Escape turn count among our configurations at $13.60$, read with the caveat above on that metric, and posts the highest MAgIC \cite{xu-etal-2024-magic} Reasoning anywhere in the paper at $0.384$, above both of our own mixtures.

Three properties of the puzzles account for the split, and each is checkable against where the advantage appears. First, Frozen Lake and Sokoban are grid-movement tasks and Collaborative Capture and Collaborative Escape are grid-movement tasks, so this is the only configuration whose training distribution overlaps an evaluation distribution in surface form and its advantage appears exactly and only there, on the two metrics that share that form, while Overcooked, which is also a grid but requires a partner to be fed and coordinated with, collapses to under half of base. Second, Guess the Number rewards carrying a consistent internal state across turns and narrowing it monotonically, which is a close match to what MAgIC Reasoning scores when it checks whether the beliefs a model writes down about others are correct. That competency is graded on the belief structures themselves and not on whether the model acts on them, which is why a policy with no partner can lead it. Third, all three puzzles terminate on a condition the model can verify alone. Every competency that instead requires another party to be moved, such as Judgment, Rationality, joint cooking in Overcooked, is the one that falls.

Read together, this row is the strongest single piece of evidence in the paper that multi-turn reinforcement learning is not by itself what produces the transfer we report. It shares the trainer, the reward shape, the interface, the step budget, and the format penalty with every social configuration, it trains on more roll-outs per step than any of them, and it has more surface overlap with two evaluation tasks than any social configuration has with any evaluation task. What it lacks is a partner, and what it fails to acquire is the set of competencies that require one. Its wins are also the reason we do not report a single aggregate score: a configuration can lead 3 of the 13 metrics while being the worst policy in the paper at what those metrics were chosen to measure.

\subsection{Removing the Reader: the Random-Partner Ablation}

This ablation replaces one function call. The three environments are identical to the persuasion games with the same rules, the same hidden states, the same thresholds, the same $3$/$2$/$3$ group partition, and the same reward computation except that inside \verb|rival_step()| the call to \verb|llm_generate()| is replaced by a routine that draws an integer uniformly from $0$--$10$. Crucially the draw is then wrapped in the same utterance the partner would have produced, \verb|<action> k </action>|, and passed through the same \verb|parse_rival_action()|, so the observation the agent reads is indistinguishable in form from the real one. It also retains the retry loop and the previous-value-on-parse-failure behavior, so the two variants differ in the distribution of the number and in nothing else. What is ablated is therefore not the presence of feedback, nor its scale, nor its format, but solely whether the number was produced by something that read the agent's message.

The effect is a partial recovery rather than a collapse, and that partiality is the finding. Against base, the random-partner row lifts MAgIC Win Rate from $0.549$ to $0.714$, Judgment from $0.250$ to $0.406$, Self-Awareness from $0.704$ to $0.783$, and ToMBench persuasion from $41.6\%$ to $44.7\%$. So an environment whose reward carries no information about the message still teaches something: the games retain their rules, their turn structure, their format discipline, and the requirement to produce a justification alongside a number, and those alone move the outcome metrics. But the same row reaches only $0.714$ and $0.406$ where the full setting reaches $0.897$ and $0.859$, and it leaves Overcooked at $35.00$, below the base model's $37.62$, where the full setting reaches $41.88$. Measured as a fraction of the base-to-full improvement, the random partner recovers about half of the Win Rate gain and only about a quarter of the Judgment gain, and none at all of the Overcooked gain. The interpretation we draw is narrow and matches the design: an uninformative reward of the right shape recovers the part of the gain attributable to the game's structure, and the part it does not recover is the part attributable to the partner actually reading.

\subsection{Removing the Mixture: Matched Single-Game Controls}

The Negotiation Grid and Taboo controls retain the generated interface, fixed partner, reward construction, GRPO setup, training budget, and evaluation grid of the corresponding mixtures, assigning all eight groups to one game. They therefore isolate diversity without changing model scale or optimization. Their transfer is selective: both can improve individual metrics, but neither reproduces the persuasion mixture's ToMBench gain or a mixture's full MAgIC profile. Since only two single games are tested and no checkpoint dominates every metric, we interpret the comparison as evidence for targeted benefits from diversity rather than a universal scaling law.

\subsection{What the Ablations Jointly Establish}

The controls remove one property at a time. Removing the partner preserves mechanical gains but weakens partner-dependent competencies. Restoring a partner while randomizing its reply recovers only part of the full gain. Finally, matched single-game training retains the complete social interface but transfers less consistently than the mixtures. Together these results support the combination of distinct games and intellectual partner feedback, while the heterogeneous checkpoint matrix rules out universal superiority.

One qualification applies to all four rows equally, and to every other configuration in the paper. Persuasion and coordination 2 are not reported at their final step: each checkpoint is selected by training and validation success rate from a $20$-step checkpoint interval, because past a certain point in every run the policy stops emitting output the parser accepts and begins collecting the format penalty at every step. The two hyper-parameter groups of Table~\ref{tab:hyperparams} differ in where the collapse lands rather than in whether it happens. Runs with a non-zero KL constraint and entropy loss collapse in the training environments themselves, while runs with both coefficients set to zero collapse in the evaluation environment instead. We have not solved this and state it as an open problem, so we report a checkpoint just before its collapse. However, a method that held the peak would be stronger than the one we report.

\bibliography{aaai2027}